\documentclass[11pt,a4paper]{article}
\usepackage[T1]{fontenc}
\usepackage[utf8]{inputenc}
\usepackage{lmodern}
\usepackage[margin=2.5cm]{geometry}
\usepackage{amsmath,amssymb}
\usepackage{graphicx}
\usepackage{booktabs}
\usepackage{array}
\usepackage{xcolor}
\usepackage[edges]{forest}
\usepackage[authoryear,round,semicolon,sort]{natbib}
\usepackage{xurl}
\usepackage[hidelinks]{hyperref}
\usepackage{caption}
\usepackage{setspace}
\usepackage{adjustbox}
\usepackage{placeins}
\usepackage{authblk}
\newcommand{\Cr}{\mathcal{C}_r}
\title{Hierarchical Sorting under Parameter Uncertainty:\\
An ELECTRE TRI-B and Stochastic Acceptability Analysis\\ of the Freedom and Prosperity Indexes}

\author[a,$\ast$]{Diogo Lima}
\author[a]{Brunno Rodrigues}
\author[a]{Helder Gomes Costa}
\affil[a]{Universidade Federal Fluminense (UFF), Niter\'oi, RJ, Brazil}

\date{Preprint --- December 30, 2026}

\begin{document}
\maketitle
\begingroup
\renewcommand{\thefootnote}{}
\footnotetext{$^\ast$Corresponding author.\\
\emph{Email addresses:} \texttt{diogofls@id.uff.br} (D.~Lima), \texttt{brunnoesr@id.uff.br} (B.~Rodrigues), \texttt{heldergc@id.uff.br} (H.~G.~Costa).}
\endgroup

\begin{abstract}
Composite indicators are widely used to compare countries, yet a single point classification can conceal heterogeneous national profiles and convey unwarranted precision. This study combines the Multiple Criteria Hierarchy Process (MCHP), ELECTRE TRI-B and Stochastic Multicriteria Acceptability Analysis (SMAA-TRI) to assess how robust the assignment of countries to ordered classes is under parameter uncertainty. Using the 2026 update of the Atlantic Council's Freedom and Prosperity Indexes, 160 countries are evaluated on 18 indicators, and category acceptability is reported at every node. When all parameters vary, six countries change their modal class at the root and the mean modal acceptability is 0.76; varying the weights alone produces almost the same loss of robustness, whereas varying thresholds and profiles alone leaves it at 0.92, and robustness recovers as the weight distribution becomes more concentrated. Discordance is decisive in about 5\% of the comparisons that pass on concordance at the root and in 13--16\% at the Freedom sub-indices. A stronger veto shifts the source of uncertainty: classes become driven by each country's weakest indicators and almost insensitive to the weights. The conclusions on weight uncertainty hold for three outranking relations and for the pessimistic and modified optimistic rules, while the coherence properties of the hierarchical model, guaranteed only for concordance-based relations, fail in less than 1\% of the assignments under the credibility index. Reported at every node, category acceptability separates stable from fragile assignments, shows that robustness is node-dependent, and indicates where preference information is most needed.
\end{abstract}


\section{Introduction}
\label{sec:introduction}

Composite indicators are widely used to compare countries and inform policy debates \citep{el2019building,eufrazio2020proposed,greco2019methodological,costa2026inequalities}. Income, although relevant, does not describe on its own the conditions under which societies flourish. The Atlantic Council's Freedom and Prosperity Indexes \citep{atlanticcouncilfreedomprosperity,campomanes2026indexes} reflect this multidimensional view by evaluating countries on dimensions related to economic, political and legal freedom and to prosperity.

Composite indicators, however, raise well-known methodological concerns \citep{oecd2008handbook,saisana2005uncertainty,greco2019methodological}. Aggregation may hide heterogeneous profiles, impose compensatory assumptions, and suggest a robustness that is warranted neither by the data nor by the preference model. Two countries with similar aggregate scores may differ substantially across dimensions, and poor performance in critical aspects may be offset by strong performance elsewhere. These issues are especially relevant when the aim is not to produce a complete ranking but to assign countries to ordered performance classes.

This article formulates the evaluation of freedom and prosperity as a multiple criteria sorting problem. ELECTRE TRI-B is suitable for this purpose: alternatives are compared with boundary profiles separating ordered categories, and indifference, preference and veto thresholds allow a non-compensatory treatment of preferences \citep{yu1992,roy1993,bouyssou2015,figueira2013overview}. The Multiple Criteria Hierarchy Process (MCHP) further allows classifications to be examined not only at the global level but also at the intermediate nodes of the criteria hierarchy \citep{corrente2012multiple,corrente2016multiple}. Recent studies have combined hierarchical structures, outranking models and robustness analysis \citep{corrente2017robust,arandarenko2020,corrente2023,xidonas2026sovereign}, but empirical evidence remains limited for ELECTRE TRI-B under simultaneous uncertainty in weights, thresholds and profiles.

The central question addressed here is how country assignments change when the parameters of a hierarchical ELECTRE TRI-B model vary within plausible ranges. To answer it, the article combines MCHP, ELECTRE TRI-B and SMAA-TRI \citep{tervonen2009}, shifting the interpretation from a single deterministic assignment to possible classes, assignment frequencies and classificatory robustness at every node of the hierarchy. The article makes five contributions:
\begin{enumerate}
\item it applies hierarchical ELECTRE TRI-B and SMAA-TRI to the most recent release of the Freedom and Prosperity Indexes (2026 update, index year 2025) and reports category acceptability not only at the global level but at every intermediate node of the hierarchy;
\item it separates the contributions of thresholds and profiles and of weights to the loss of robustness, and shows how the concentration of the hierarchical Dirichlet distribution used to sample the weights governs it, so that the weight distribution is a modelling choice rather than a neutral default;
\item it quantifies how often the discordance principle is active and how often it is decisive for the assignment, at each node of the hierarchy, tests a normalised credibility index in which the discordances are compared with the concordance relative to the weight mass of each node, and shows that the strength of the veto and the way discordance is activated at the intermediate nodes determine whether robustness depends on the weights or on the weakest indicators of each country;
\item it shows that the conclusions on weight uncertainty do not depend on the outranking relation or on the assignment rule of the hierarchical model, and it documents how often the coherence properties of hierarchical ELECTRE TRI-B, which are guaranteed only for concordance-based relations, fail under the credibility index;
\item it relates robustness to a typology of national profiles and explains, through illustrative cases, the mechanisms behind changes of class (the position of the profiles with respect to near-boundary indicators and the weight received by the branches where a country's weak indicators lie) and derives practical guidance on how node-specific cutting levels should be set.
\end{enumerate}

The remainder of the article is organised as follows. Section~\ref{sec:literature_review} reviews the related literature. Section~\ref{sec:data} describes the data. Section~\ref{sec:methodology} presents the methodological framework and the experimental design. Section~\ref{sec:results} reports the results, Section~\ref{sec:discussion} discusses their implications and limitations, and Section~\ref{sec:conclusion} concludes.

\section{Related works}
\label{sec:literature_review}

In recent academic literature, MCHP \citep{corrente2012multiple,corrente2013multiple,corrente2016multiple} has become a well-established framework for problems whose criteria are organised in a hierarchy: preference parameters and recommendations can be defined and examined at each node, and not only at the root. MCHP has been applied in several contexts, including innovation assessment \citep{alvarez2022}, investment portfolio analysis \citep{bernal2021}, quality assessment of public hospitals \citep{ricardo2024}, ranking of universities \citep{angilella2016robust,corrente2017robust}, migration \citep{arandarenko2020} and sustainable development \citep{angilella2018}.

The MCHP structure is particularly relevant in sorting problems, where alternatives must be assigned to predefined, ordered categories. The classes at the intermediate nodes show how the aggregate class of an alternative relates to its performance on each dimension of the problem. MCHP has been combined with different sorting methods, such as ELECTRE-based methods \citep{corrente2016multiple,arandarenko2020,ricardo2024}, FlowSort-based approaches \citep{pelissari2021multiple}, additive value functions \citep{corrente2017multiple} and Choquet integrals \citep{arcidiacono2021}.

In this study, MCHP is combined with ELECTRE TRI-B, an outranking-based sorting method originally introduced by \citet{yu1992} and \citet{roy1993}, in which each alternative is compared with boundary profiles separating consecutive categories (see also \citet{almeidadias2010tric} for the variant based on characteristic reference actions, and \citet{bouyssou2015} for the relations between the two). ELECTRE methods build an outranking relation expressing the degree to which one alternative is at least as good as another \citep{figueira2013overview}. The relation rests on a concordance principle, which measures the strength of the coalition of criteria supporting the assertion, and on a discordance principle, which accounts for criteria that strongly oppose it. The resulting aggregation is non-compensatory, since a very poor performance on one criterion cannot be fully offset by good performances elsewhere. In ELECTRE TRI-B, the assignment depends on the credibility of the outranking relation between alternatives and profiles, modulated by indifference, preference and veto thresholds. The extension of ELECTRE TRI-B to a hierarchy of criteria adopted here follows \citet{corrente2016multiple}, which defines concordance and credibility indices at every non-elementary node and establishes conditions on the cutting levels that ensure coherence between the outranking at a node and at its direct subcriteria.

When ordinal classification problems are structured hierarchically, the recommendation gains in interpretability and in fidelity to the phenomenon under evaluation \citep{arandarenko2020,pelissari2021multiple,ricardo2024,arcidiacono2021}. These studies also suggest that such models are most informative when the robustness of the classification under parameter uncertainty is assessed. Stochastic Multicriteria Acceptability Analysis (SMAA) \citep{lahdelma2001smaa2,tervonen2007implementing} explores the space of admissible parameters by Monte Carlo simulation. SMAA-TRI \citep{tervonen2009} extends it to ELECTRE TRI: weights, thresholds, profiles and the cutting level are treated as uncertain quantities, the alternatives are sorted for each sampled configuration, and the results are summarised in category acceptability indices recording how frequently each alternative is assigned to each class. Robustness is understood here in this stochastic sense, as the frequency with which an assignment holds over the sampled parameters. It differs from robustness in robust ordinal regression, which derives necessary and possible assignments from all the parameter values compatible with the preference information provided by the decision maker \citep{greco2011electregkms}, an approach that has also been combined with MCHP and SMAA \citep{angilella2016robust,arcidiacono2021}. In SMAA, a lack of weight information is commonly represented by sampling weights uniformly from the simplex \citep{tervonen2007implementing}; how this choice should be extended to a hierarchy, and how much it drives the conclusions, has received little attention.

Combining MCHP, ELECTRE TRI-C, imprecise weight elicitation and SMAA to classify Serbian municipalities by migration potential, \citet{arandarenko2020} showed that integrating hierarchy and robustness yields classifications more informative than a single final assignment. \citet{pelissari2021multiple} proposed SMAA--FFS--H, integrating hierarchical FlowSort, fuzzy logic and SMAA to classify research institutions by operational maturity. \citet{ricardo2024} combined ELECTRE TRI-nC and MCHP to assess Portuguese public hospitals and \citet{arcidiacono2021} developed a robust sorting model with hierarchically structured interacting criteria based on the Choquet integral, MCHP, robust ordinal regression and SMAA. Closest to the present study, \citet{xidonas2026sovereign} applied MCHP, ELECTRE III and SMAA to the environmental, social and governance performance of 24 sovereigns, ranking them at the global level and within each macro-criterion over the weight vectors compatible with an importance ordering of the criteria provided by experts. The present study addresses instead a sorting problem, samples the thresholds and profiles together with the weights, and examines how often discordance decides the assignment at each node. In the composite-indicator literature, uncertainty and sensitivity analyses are recommended as a standard quality check \citep{saisana2005uncertainty,oecd2008handbook}; the present study applies this principle to a non-compensatory sorting model.

\section{Data}
\label{sec:data}

The data are drawn from the 2026 update of the Atlantic Council's Freedom and Prosperity Indexes \citep{campomanes2026indexes,atlanticcouncilfreedomprosperity}, which covers 171 countries from 1995 to 2025; the latest index year (2025) is used. After excluding the 11 countries with missing values in at least one of the indicators considered at the moment of the download (Afghanistan, Equatorial Guinea, Eritrea, Maldives, Sao Tome and Principe, Solomon Islands, South Sudan, Taiwan, Turkmenistan, Uzbekistan and Vanuatu), the dataset contains 160 countries. The rows with regional or group averages included in the distributed file are not alternatives and were removed.

\begin{figure}[!htbp]
\centering
\resizebox{0.97\textwidth}{!}{%
\begin{forest}
  forked edges,
  for tree={grow'=0, draw, rounded corners, font=\footnotesize, edge={-},
    parent anchor=east, child anchor=west, anchor=west, l sep=6mm, s sep=1.6mm, align=center},
  [Freedom and\\Prosperity, fill=gray!15, for children={l sep=7mm}, s sep=6mm
    [Freedom
      [Economic
        [Property rights] [Trade freedom] [Investment freedom] [Women's economic freedom]]
      [Political
        [Elections] [Civil liberties] [Political rights] [Legislative constraints on the executive]]
      [Legal
        [Clarity of the law] [Judicial independence and effectiveness] [Bureaucracy and corruption] [Security]]
    ]
    [Prosperity
      [Income] [Environment] [Opportunities for minorities] [Health] [Education] [Income equality]]
  ]
\end{forest}}
\caption{Criteria hierarchy of the 2026 update of the Freedom and Prosperity Indexes (18 elementary indicators).}
\label{fig:criteria}
\end{figure}
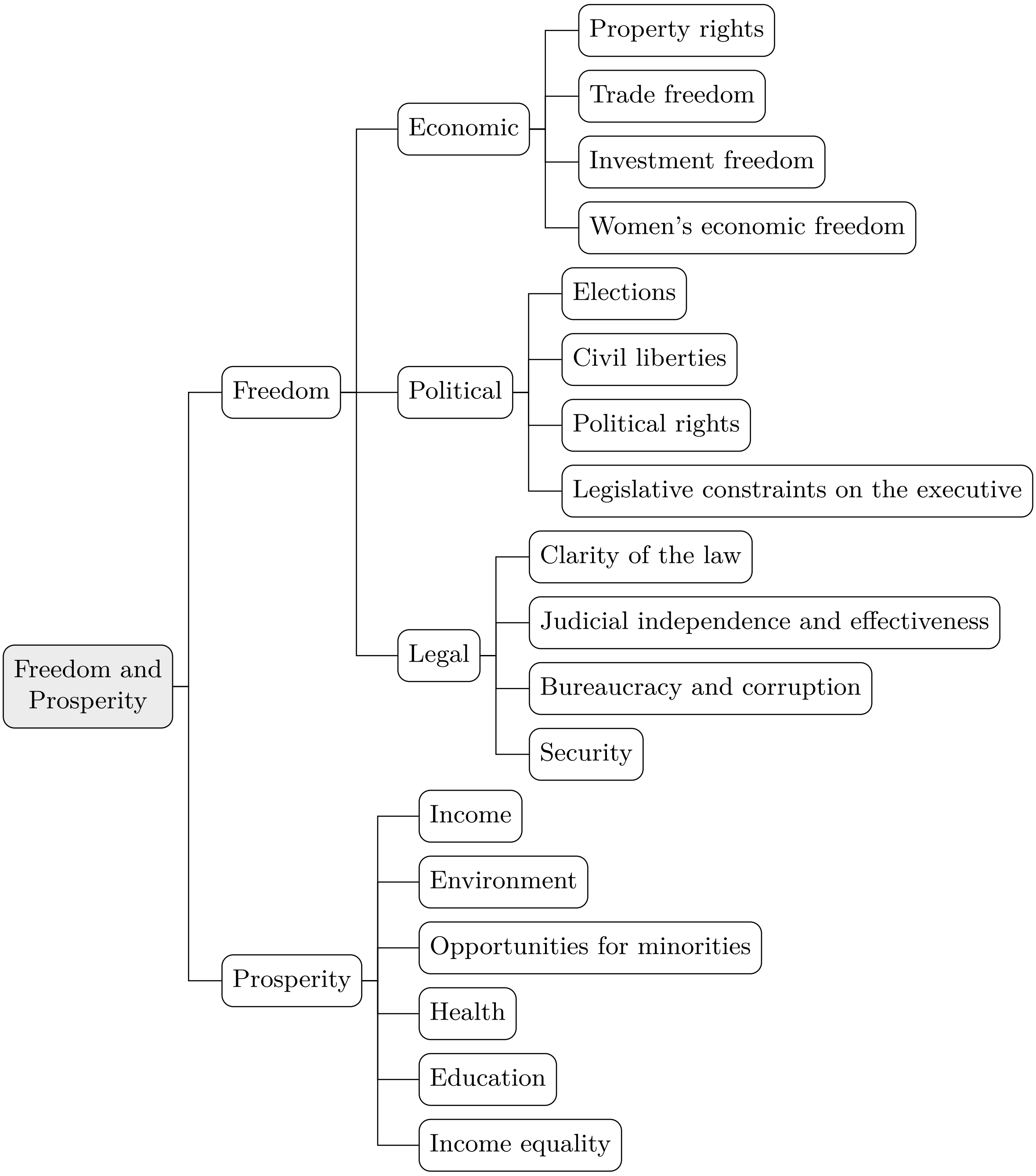

The 2026 update introduced three methodological changes with respect to previous editions \citep{negrea2024atlas}: the investment freedom component was revised to combine several measures of openness, the security component was complemented with violent-death data, and the informality component was removed from the Legal sub-index because it is difficult to measure reliably across countries \citep{campomanes2026indexes}. The hierarchy therefore has 18 elementary indicators (Figure~\ref{fig:criteria}): four in each Freedom sub-index (Economic, Political and Legal) and six under Prosperity. Because the whole series is recomputed with each update, the values for any given year differ from those published in earlier editions.

All elementary indicators are provided on a common 0--100 scale, with higher values always indicating more freedom or prosperity, so that all criteria are to be maximised. Some indicators are reversed in the original source; for instance, higher income-equality scores denote a smaller share of income accrued to the top 10\% of earners. Details on the construction of each indicator are given in \citet{negrea2024atlas} and \citet{campomanes2026indexes}. Table~\ref{tab:decision_matrix} presents an excerpt of the decision matrix.

\begin{table}[!htbp]
\centering
\caption{Excerpt of the decision matrix (index year 2025): five countries evaluated on six of the 18 elementary indicators.}
\label{tab:decision_matrix}
\small
\begin{adjustbox}{max width=\textwidth}\begin{tabular}{lcccccc}
\toprule
 & Economic & \multicolumn{2}{c}{Political} & Legal & \multicolumn{2}{c}{Prosperity} \\
\cmidrule(lr){2-2}\cmidrule(lr){3-4}\cmidrule(lr){5-5}\cmidrule(lr){6-7}
Country & \shortstack{Trade\\freedom} & \shortstack{Political\\rights} & \shortstack{Civil\\liberties} & Security & Income & Education \\
\midrule
Denmark        & 90.3 & 95.5 & 95.4 & 81.5 & 87.3 & 93.4 \\
Italy          & 91.8 & 81.6 & 92.1 & 75.1 & 82.1 & 82.5 \\
Brazil         & 79.2 & 89.6 & 84.6 & 52.9 & 64.4 & 72.0 \\
South Africa   & 76.8 & 85.4 & 85.5 & 50.1 & 57.8 & 77.0 \\
Yemen          & 47.0 & 25.5 & 12.9 & 24.3 & 16.9 & 39.1 \\
\bottomrule
\end{tabular}
\end{adjustbox}
\end{table}

\section{Methodology}
\label{sec:methodology}

The comparative assessment of countries is modelled as a hierarchically structured multicriteria sorting problem. MCHP structures the criteria, ELECTRE TRI-B provides the sorting mechanism with boundary profiles, and SMAA explores parameter uncertainty and estimates category acceptability.

\subsection{MCHP ELECTRE TRI-B formulation}
\label{subsec:electre_tri}

Let $A=\{a_1,\ldots,a_m\}$ denote the set of alternatives (the countries) and $G$ the hierarchical family of criteria, with root node $g_0$; internal nodes represent macro-criteria and sub-criteria, and leaves represent elementary criteria. Let $C=\{C_1,\ldots,C_K\}$ be the ordered classes, $C_1$ the least preferred and $C_K$ the most preferred, and $B=\{b_1,\ldots,b_{K-1}\}$ the boundary profiles, $b_h$ separating $C_h$ and $C_{h+1}$. Four classes and three profiles are considered. For any node $g_r$, $E(g_r)$ denotes the set of elementary criteria descending from $g_r$; $E(g_0)$ contains all 18 indicators.

For each elementary criterion $g_t$, indifference, preference and veto thresholds $0\le q_t\le p_t\le v_t$ are defined. Given an alternative $a_i$ and a profile $b_h$, and writing $\Delta_t=g_t(b_h)-g_t(a_i)$, the partial concordance and discordance indices are
\begin{equation}
\label{eq_partial}
\begin{gathered}
c_t(a_i,b_h)=
\begin{cases}
1, & \Delta_t\le q_t,\\
\dfrac{p_t-\Delta_t}{p_t-q_t}, & q_t<\Delta_t<p_t,\\
0, & \Delta_t\ge p_t,
\end{cases}
\\[6pt]
d_t(a_i,b_h)=
\begin{cases}
0, & \Delta_t\le p_t,\\
\dfrac{\Delta_t-p_t}{v_t-p_t}, & p_t<\Delta_t<v_t,\\
1, & \Delta_t\ge v_t.
\end{cases}
\end{gathered}
\end{equation}
Following \citet{corrente2016multiple}, the concordance at node $g_r$ is the weighted sum of the partial concordances of the elementary criteria descending from it,
\begin{equation}
\label{eq_concordance_global}
\Cr(a_i,b_h)=\sum_{t\in E(g_r)} w_t\, c_t(a_i,b_h),
\end{equation}
where $w_t$ is the global weight of criterion $g_t$, and $\sum_{t\in E(g_0)}w_t=1$. Unlike formulations normalised by the local sum of weights, the node concordance preserves the weight mass of the global weighting system and therefore ranges between 0 and $W_r=\sum_{t\in E(g_r)}w_t$. The credibility of the outranking at node $g_r$ is
\begin{equation}
\label{eq_credibility}
\sigma_r(a_i,b_h)=\Cr(a_i,b_h)\prod_{\substack{t\in E(g_r)\\ d_t(a_i,b_h)>\Cr(a_i,b_h)}}\frac{1-d_t(a_i,b_h)}{1-\Cr(a_i,b_h)} ,
\end{equation}
which reproduces the standard logic of ELECTRE methods: the concordance is penalised whenever some criterion exhibits a discordance greater than it. The outranking relation is the credibility-based one (relation O3 in \citet{corrente2016multiple}):
\begin{equation}
\label{eq_outranking}
a_i S_r b_h \iff \sigma_r(a_i,b_h)\ge\lambda_r ,
\end{equation}
where $\lambda_r$ is the cutting level of node $g_r$. The cutting levels are derived from a base level $\bar\lambda=0.75$ applied to the weight mass of each node,
\begin{equation}
\label{eq_cutting}
\lambda_r=\bar{\lambda}\,W_r ,
\end{equation}
which keeps $\lambda_r$ in the admissible interval $[W_r/2,W_r]$ of \citet{corrente2016multiple} and makes the cutting levels additive across the hierarchy, $\lambda_r=\sum_j\lambda_{(r,j)}$ over the direct subcriteria of $g_r$: when all elementary criteria are pseudo-criteria, this is the condition that Theorem~3.1 of \citet{corrente2016multiple} establishes for the coherence between the outranking at a node and at its direct subcriteria under the concordance-based relations (Section~\ref{subsec:alt_rules}).

The assignment rule is the pessimistic one: each alternative is compared with the profiles from the best to the worst, and it is assigned to the class immediately above the first profile it outranks; if no profile is outranked, it is assigned to $C_1$. Denoting by $k^\ast$ the greatest index such that $a_i S_r b_{k^\ast-1}$, the class of $a_i$ at node $g_r$ is $\Gamma_r(a_i)=C_{k^\ast}$.

\subsection{Alternative outranking relations and assignment rules}
\label{subsec:alt_rules}

The sensitivity analysis of Section~\ref{subsec:res_sensitivity} replaces the credibility-based relation and the pessimistic rule with the alternatives defined by \citet{corrente2016multiple}. Relation O1 uses the concordance alone, $a_i S_r b_h \iff \Cr(a_i,b_h)\ge\lambda_r$, and relation O2 adds a binary veto: $a_i S_r b_h$ if and only if $\Cr(a_i,b_h)\ge\lambda_r$ and no criterion $g_t$, $t\in E(g_r)$, has $g_t(b_h)-g_t(a_i)\ge v_t$. The three relations thus differ in how they treat a criterion on which the alternative is much worse than the profile: it is ignored (O1), it is decisive only beyond the veto threshold (O2), or it penalises the concordance progressively (O3).

The optimistic rule compares the alternative with the profiles from the worst to the best and assigns it to the class immediately below the first profile that is preferred to it at node $g_r$, i.e.\ such that $b_h S_r a_i$ and not $a_i S_r b_h$; if no profile is preferred to $a_i$, it is assigned to $C_K$. The tests $b_h S_r a_i$ use the same indices with the roles of $a_i$ and $b_h$ exchanged.

In a hierarchy, the classes at different nodes must also be consistent with each other. Under O1 and O2, when all elementary criteria are pseudo-criteria and the cutting levels are additive, the outranking at a node is coherent with that at its direct subcriteria (Theorem~3.1 and Corollary~3.2 of \citet{corrente2016multiple}), and the pessimistic class at a node lies between the lowest and the highest class at its direct subcriteria (their Theorem~4.1). The optimistic class is bounded above by the highest class at the subcriteria but may fall below the lowest one (their Note~4.1), which led \citet{corrente2016multiple} to propose a modified optimistic rule: the class at $g_r$ is $C_{k'}$ with $k'=\max\{k,\min_j k_{(r,j)}\}$, where $C_k$ is the optimistic class at $g_r$ and $C_{k_{(r,j)}}$ are the classes at its direct non-elementary subcriteria. The rule is applied from the bottom of the hierarchy upwards, so that the bound refers to the classes reported for the subcriteria; nodes whose descendants are all elementary criteria (the three Freedom sub-indices and Prosperity) are not affected.

These guarantees do not extend to the credibility-based relation. Because $\sigma_r$ is not additive over the subcriteria, the same partial discordance can be active at a subcriterion, where the concordance is small, and inactive at its parent, where the concordance is larger; conversely, the attenuation factor of a discordant criterion applies at the parent to the whole concordance, including the part contributed by subcriteria with no discordance. The first mechanism can place the class at a node above the highest class of its subcriteria, the second below the lowest one, and no choice of additive cutting levels prevents either. Coherence under O3 is therefore  empirically examined in Section~\ref{subsec:res_sensitivity} by recording in each run the assignments that fall outside the range of the classes at the direct subcriteria.

\subsection{Baseline configuration}
\label{subsec:baseline_config}

The model is first run with fixed parameters, which yields the baseline classification used as a reference for the stochastic analyses. All criteria share the thresholds $q_t=4$, $p_t=6$ and $v_t=40$, and the profiles are $g_t(b_1)=40$, $g_t(b_2)=60$ and $g_t(b_3)=80$. The three profiles define four absolute performance levels on the common 0--100 scale of the indicators (below 40, 40 to 60, 60 to 80 and above 80). The categories of the Freedom and Prosperity Indexes are instead a relative ordering of the countries in four equal groups by index score in each year \citep{atlanticcouncilfreedomprosperity}, with cut-offs in 2025 at about 48, 64 and 76 for Freedom and 54, 68 and 78 for Prosperity. Absolute profiles give each class the same meaning whatever the number of countries or the index year, and they do not fix the share of countries in each class; the middle and upper profiles lie within about eight points of the 2025 cut-offs, whereas the lower profile is 8 to 14 points below them, and the uncertainty of the three values is represented in the SMAA analysis by sampling each profile within five points of its baseline value. The total weight mass is divided equally among the immediate descendants of each node and propagated multiplicatively down to the leaves. Freedom and Prosperity thus receive $0.5$ each, each Freedom sub-index $1/6$, each Freedom indicator $1/24$, and each Prosperity indicator $1/12$. With $\bar\lambda=0.75$, the cutting levels are $0.75$ at the root, $0.375$ at Freedom and Prosperity, and $0.125$ at each sub-index. Table~\ref{tab:baseline_params} summarises the reference values, which are also the centres of the sampling intervals of Section~\ref{subsec:smaa}.

\begin{table}[!htbp]
\centering
\caption{Baseline (reference) configuration and sampling intervals. $^\dagger$The modified optimistic rule and relations O1 and O2 are examined in Section~\ref{subsec:res_sensitivity}. $^\ddagger$Lower centres, down to 15, are examined in Section~\ref{subsec:res_veto}. $^\S$Fixed weights and $\alpha\in\{2,5,10\}$ are examined in Sections~\ref{subsec:res_sources} and~\ref{subsec:res_alpha}.}
\label{tab:baseline_params}
\small
\begin{adjustbox}{max width=\textwidth}
\begin{tabular}{llcc}
\toprule
Parameter & Symbol & Baseline & SMAA sampling \\
\midrule
Number of classes / profiles & $K$, $K-1$ & 4 / 3 & fixed \\
Indifference threshold & $q_t$ & 4 & $U(3,5)$ \\
Preference threshold & $p_t$ & 6 & $U(5,7)$ \\
Veto threshold & $v_t$ & 40 & $U(35,45)^\ddagger$ \\
Lower profile & $g_t(b_1)$ & 40 & $U(35,45)$ \\
Middle profile & $g_t(b_2)$ & 60 & $U(55,65)$ \\
Upper profile & $g_t(b_3)$ & 80 & $U(75,85)$ \\
Criteria weights & $w_t$ & equal split & Dirichlet, $\alpha=1^\S$ \\
Base cutting level & $\bar\lambda$ & 0.75 & fixed \\
Assignment rule & -- & pessimistic & fixed$^\dagger$ \\
Outranking relation & -- & credibility-based (O3) & fixed$^\dagger$ \\
\bottomrule
\end{tabular}
\end{adjustbox}
\end{table}

\subsection{Treatment of parameter uncertainty through SMAA-TRI}
\label{subsec:smaa}

Given a node $g_r$, an alternative $a_i$, a class $C_k$ and $N$ simulation runs, the class acceptability index is
\begin{equation}
\label{eq_acceptability}
\pi_{i,r}^{(k)}=\frac{1}{N}\sum_{s=1}^{N}\mathbf{1}\!\left(\Gamma_r^{(s)}(a_i)=C_k\right),
\end{equation}
where $\Gamma_r^{(s)}(a_i)$ is the class assigned to $a_i$ at node $g_r$ in run $s$. The modal class is the class with the highest acceptability $\pi^{\max}_{i,r}=\max_k \pi_{i,r}^{(k)}$. In each run, the thresholds and profiles are sampled independently for every criterion from the intervals of Table~\ref{tab:baseline_params}, which preserve the ordering $q_t<p_t<v_t$ and $g_t(b_1)<g_t(b_2)<g_t(b_3)$. All analyses use $N=10{,}000$ runs; the Monte Carlo standard error of an acceptability index is therefore at most $0.5/\sqrt{N}=0.005$.

When the weights vary, a hierarchical Dirichlet scheme is used. At a node with weight mass $W_r$ and $d$ immediate descendants, the fractions $(\theta_1,\ldots,\theta_d)$ are drawn from a symmetric Dirichlet distribution with concentration $\alpha$,
\begin{equation}
\label{eq_dirichlet}
(\theta_1,\ldots,\theta_d)\sim\mathrm{Dirichlet}(\alpha,\ldots,\alpha),\qquad \sum_{j=1}^d\theta_j=1,
\end{equation}
and each descendant receives $W_{r,j}=\theta_j W_r$; the procedure is repeated recursively down to the leaves, so that the weights always sum to one and the cutting levels \eqref{eq_cutting} are recomputed in each run. With $\alpha=1$ the fractions are uniform on the simplex at every node; larger values of $\alpha$ concentrate them around the equal split, which is recovered as $\alpha\to\infty$. Uniform sampling on the local simplex of each node does not imply uniform sampling on the global simplex of the 18 elementary criteria: the procedure gives sibling nodes equal expected weights, so that Freedom and Prosperity each receive 0.5 in expectation, and a Freedom indicator 1/24 against 1/12 for a Prosperity indicator. The equal split of the baseline is therefore the expected allocation of the weights, not a constraint imposed on individual runs. %

\subsection{Experimental design}
\label{subsec:experimental_design}

The analysis has two parts. The \emph{main SMAA analysis} samples all parameters simultaneously: the thresholds and profiles from the intervals of Table~\ref{tab:baseline_params}, and the weights from the hierarchical Dirichlet distribution with $\alpha=1$, the usual SMAA representation of the absence of weight information. Six additional analyses then address specific questions, on the same hierarchy and with the same parameter draws:
\begin{itemize}
\item \textbf{Sources of uncertainty} (Section~\ref{subsec:res_sources}): the main analysis is repeated varying only the thresholds and profiles, with the weights fixed at the equal split, and varying only the weights, with the thresholds and profiles fixed at their baseline values.
\item \textbf{Concentration of the weight distribution} (Section~\ref{subsec:res_alpha}): $\alpha\in\{2,5,10\}$, between uniform sampling ($\alpha=1$) and fixed weights ($\alpha\to\infty$).
\item \textbf{Activation of the discordance principle} (Section~\ref{subsec:res_discordance}): a country--profile comparison at node $g_r$ is said to have \emph{active} discordance if at least one criterion has $d_t>\Cr$, a \emph{full veto} if $\sigma_r=0$ although $\Cr>0$, and \emph{decisive} discordance if the concordance passes the cutting level ($\Cr\ge\lambda_r$) but the credibility does not ($\sigma_r<\lambda_r$), so that the outranking is rejected because of discordance. The baseline, the main analysis, the fixed-weights scenario and the runs with $\alpha\in\{2,5,10\}$ are also repeated with a normalised credibility index, in which the discordances are compared with the concordance relative to the weight mass of each node.
\item \textbf{Strength of the veto} (Section~\ref{subsec:res_veto}): the centre of the veto threshold is lowered from 40 to 15 in steps of five points, with baseline $v_t=c$ and $v_t\sim U(c-5,c+5)$, and the main analysis and the fixed-weights scenario are repeated for each centre $c$.
\item \textbf{Cutting level} (Section~\ref{subsec:res_lambda}): a deterministic sweep of $\bar\lambda$ between 0.60 and 0.90.
\item \textbf{Outranking relation and assignment rule} (Section~\ref{subsec:res_sensitivity}): the baseline, the main analysis, the fixed-weights scenario and the runs with $\alpha\in\{2,5,10\}$ are repeated with each of the three relations (O1, O2, O3) combined with the pessimistic and the modified optimistic rules; for each configuration, the assignments at the root and at Freedom---the two nodes with non-elementary subcriteria---are compared in each run with the lowest and highest class at their direct subcriteria.
\end{itemize}
Thresholds and profiles are drawn from one random stream and the weights from a separate one, so that differences between scenarios reflect only the parameters that are changed.

\section{Results}
\label{sec:results}

\subsection{Baseline classification}
\label{subsec:res_baseline}

\begin{figure}[!htbp]
\centering
\includegraphics[width=0.85\textwidth]{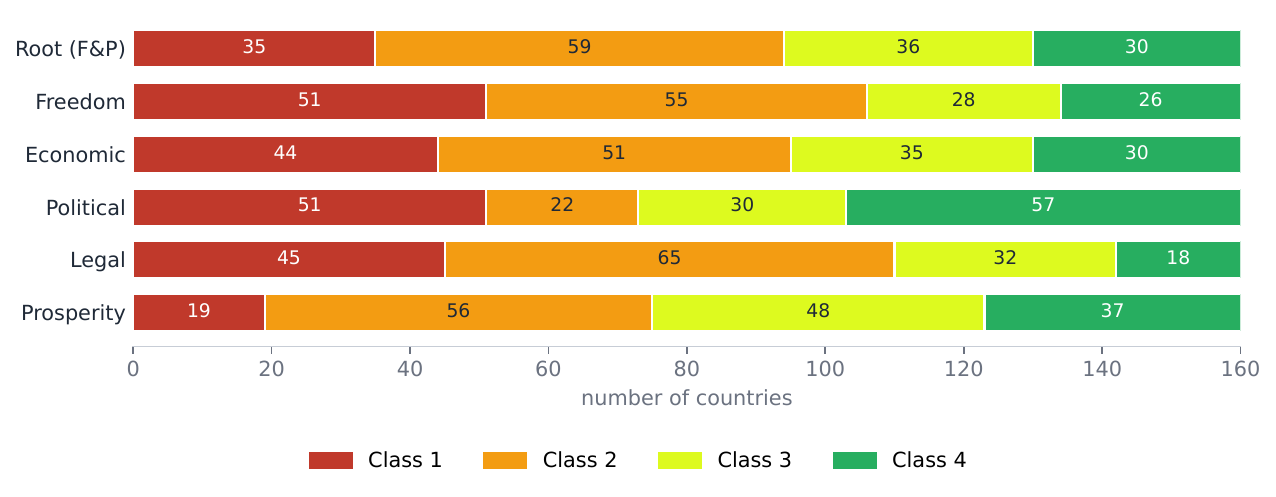}
\caption{Baseline classification: number of countries per class at each node of the hierarchy.}
\label{fig:baseline}
\end{figure}

At the root, the 160 countries are distributed as follows: 35 in Class~1, 59 in Class~2, 36 in Class~3 and 30 in Class~4 (Figure~\ref{fig:baseline}). Most countries are therefore at an intermediate level of aggregate performance. ``Freedom'' is more restrictive than ``Prosperity'': 106 countries are in Classes~1--2 at Freedom (51 and 55), against 75 at Prosperity, where only 19 countries are in Class~1. Among the Freedom sub-indices, ``Political'' is strongly polarised, with 51 countries in Class~1 and 57 in Class~4 but only 22 and 30 in the intermediate classes; ``Legal'' is concentrated in Class~2 (65) and has the fewest countries in Class~4 (18); and ``Economic'' is spread across Classes~1--3 (44, 51 and 35). Because the distributions differ so much across nodes, a well-defined class at the root may coexist with very different classes in the branches.

\subsection{Main SMAA analysis}
\label{subsec:res_main}

\begin{figure}[!tbp]
\centering
\includegraphics[width=\textwidth]{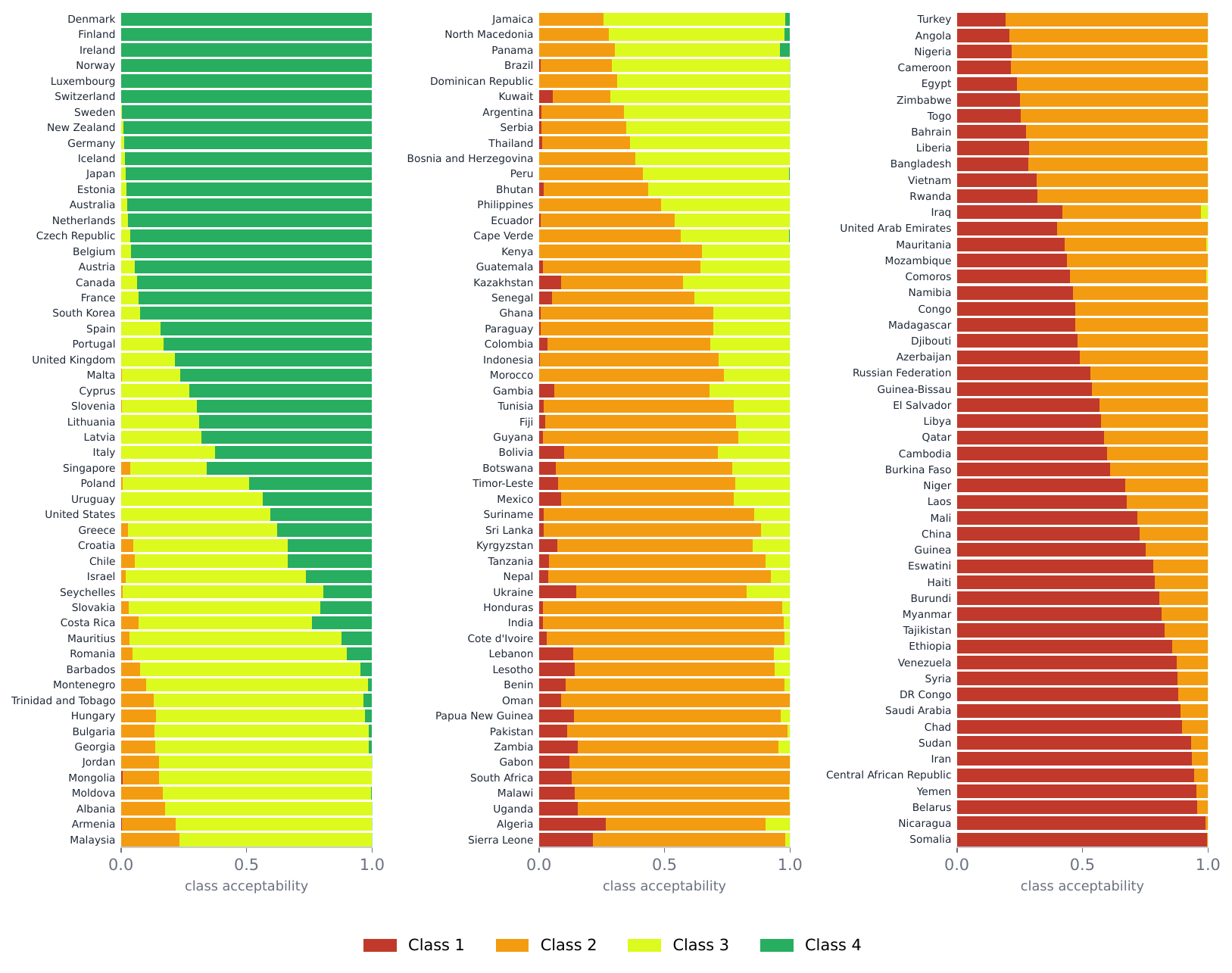}
\caption{Main SMAA analysis (all parameters vary, $\alpha=1$): class acceptability of each country at the root node. Countries are ordered by expected class.}
\label{fig:exp2}
\end{figure}

\begin{figure}[!htbp]
\centering
\includegraphics[width=\textwidth]{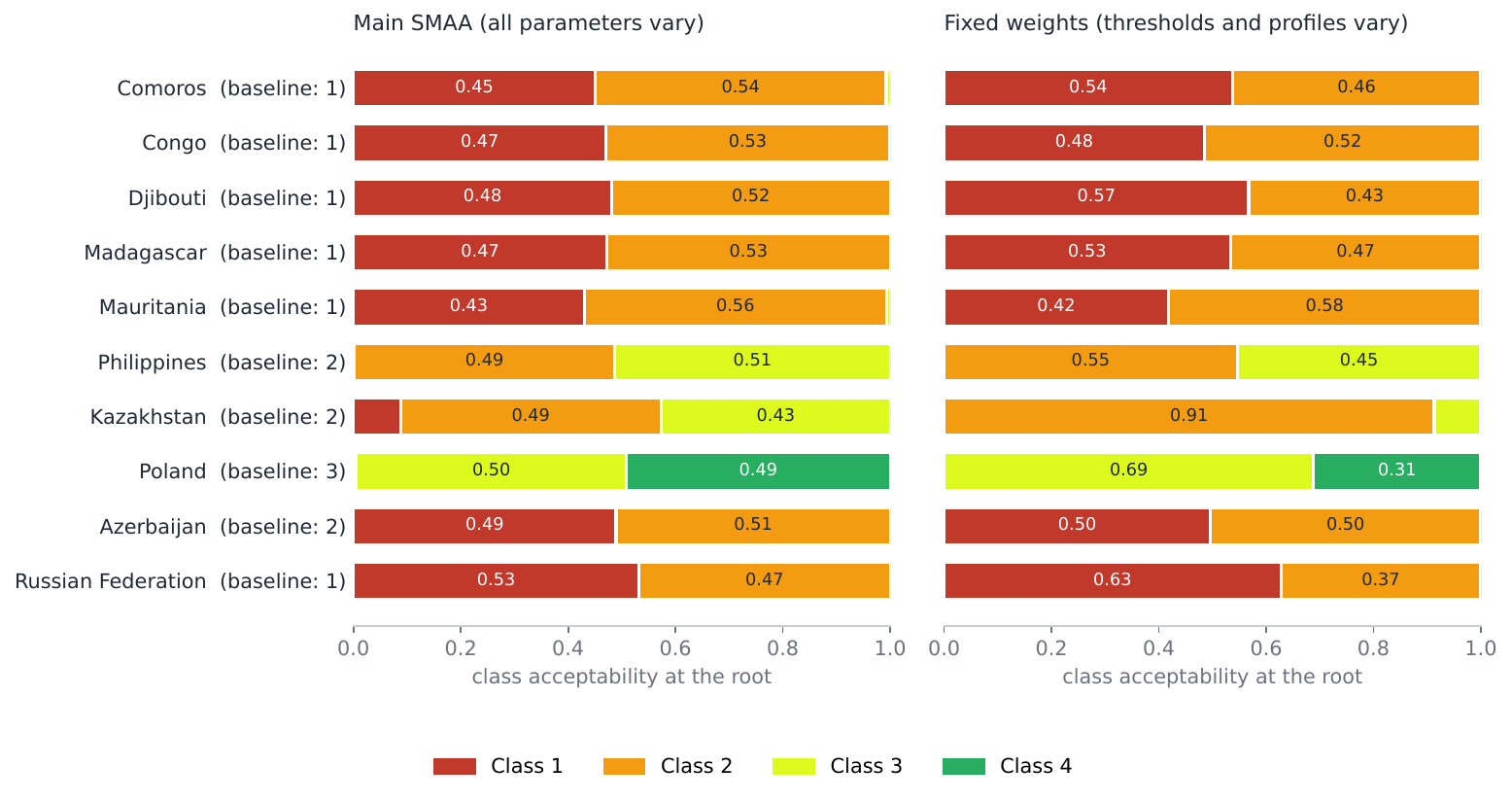}
\caption{Countries that change their modal class or lie close to a 50/50 split: root acceptability in the main SMAA analysis and with fixed weights.}
\label{fig:borderline}
\end{figure}

When all parameters vary, each assignment is qualified by its acceptability (Figure~\ref{fig:exp2}). The mean acceptabilities at the root are 0.21, 0.36, 0.23 and 0.19 for Classes~1--4, close to the baseline distribution, but the set of plausible classes of each country is wide: 137 countries have an acceptability of at least 0.05 in two or more classes, 26 have a modal acceptability below 0.6, and only three have a unit acceptability in a single class. Six countries change their modal class at the root with respect to the baseline (Table~\ref{tab:changes}): Comoros, Congo, Djibouti, Madagascar and Mauritania (from Class~1 to Class~2) and the Philippines (from Class~2 to Class~3), all with a modal acceptability between 0.51 and 0.56. The most ambiguous cases are Kazakhstan (0.486/0.426 between Classes~2 and~3), Poland (0.503/0.491 between Classes~3 and~4), Azerbaijan (0.489/0.511 between Classes~1 and~2) and the Philippines (0.485/0.513 between Classes~2 and~3), see Figure~\ref{fig:borderline}. At the opposite extreme, countries with uniformly high or uniformly low performance remain robust: Denmark, Finland, Ireland, Luxembourg, Norway, Sweden and Switzerland keep an acceptability of at least 0.995 in Class~4, and Somalia in Class~1.

\begin{table}[!htbp]
\centering
\caption{Countries whose modal class at the root differs from the baseline class, in the main SMAA analysis and with fixed weights (thresholds and profiles varying).}
\label{tab:changes}
\small
\begin{adjustbox}{max width=\textwidth}\begin{tabular}{llccc}
\toprule
Scenario & Country & Baseline class & Modal class & Modal acceptability \\
\midrule
Main SMAA & Comoros & $C_1$ & $C_2$ & 0.542 \\
 & Congo & $C_1$ & $C_2$ & 0.527 \\
 & Djibouti & $C_1$ & $C_2$ & 0.519 \\
 & Madagascar & $C_1$ & $C_2$ & 0.528 \\
 & Mauritania & $C_1$ & $C_2$ & 0.563 \\
 & Philippines & $C_2$ & $C_3$ & 0.513 \\
\addlinespace
Fixed weights & Congo & $C_1$ & $C_2$ & 0.515 \\
 & Mauritania & $C_1$ & $C_2$ & 0.582 \\
\bottomrule
\end{tabular}
\end{adjustbox}
\end{table}

Robustness also differs across nodes. The mean modal acceptability is lowest at the root (0.76), at Prosperity (0.78) and at Freedom (0.80), and highest at the Political sub-index (0.87), with the Economic (0.82) and Legal (0.84) sub-indices in between.

\subsection{Sources of uncertainty}
\label{subsec:res_sources}

Table~\ref{tab:sources} compares the main analysis with two partial scenarios, in which only the thresholds and profiles, or only the weights, vary. Varying the weights alone produces almost all the loss of robustness of the main analysis: the mean modal acceptability at the root is 0.78, against 0.76 when all parameters vary, the number of countries below 0.6 is the same (26), and the same pattern holds at every node. Varying only the thresholds and profiles, by contrast, leaves the classification close to the baseline: the mean modal acceptability is 0.92 at the root and between 0.90 and 0.94 at the other nodes, 73 countries have a unit acceptability, and only Congo and Mauritania change their modal class. In this scenario the uncertainty concentrates on countries that lie close to a profile on several indicators. The eleven countries with a modal acceptability below 0.6 include Azerbaijan (0.496/0.504 between Classes~1 and~2), Congo (0.485/0.515), Namibia (0.457/0.543) and the Philippines (0.546/0.454 between Classes~2 and~3), and they include all six countries whose modal class changes in the main analysis. 

\begin{table}[!htbp]
\centering
\caption{Sources of uncertainty: mean modal-class acceptability at each node when only the thresholds and profiles vary (weights fixed at the equal split), when only the weights vary (thresholds and profiles fixed at the baseline), and when all parameters vary (main SMAA analysis). $\Delta$: countries whose modal class at the root differs from the baseline; $<0.6$: countries whose modal acceptability at the root is below 0.6.}
\label{tab:sources}
\small
\begin{adjustbox}{max width=\textwidth}\begin{tabular}{lcccccccc}
\toprule
 & \multicolumn{6}{c}{Mean modal acceptability} & & \\
\cmidrule(lr){2-7}
Parameters that vary & Root & Freedom & Economic & Political & Legal & Prosperity & $\Delta$ & $<0.6$ \\
\midrule
Thresholds and profiles only & 0.92 & 0.94 & 0.91 & 0.93 & 0.92 & 0.90 & 2 & 11 \\
Weights only & 0.78 & 0.81 & 0.85 & 0.88 & 0.86 & 0.81 & 8 & 26 \\
All parameters (main SMAA) & 0.76 & 0.80 & 0.82 & 0.87 & 0.84 & 0.78 & 6 & 26 \\
\bottomrule
\end{tabular}
\end{adjustbox}
\end{table}

This attribution is conditional on the variation that is admitted. The thresholds and profiles vary within one and five points of their baseline values, whereas the uniform hierarchical Dirichlet distribution admits almost any split of the weights; with more concentrated weights the balance shifts (Section~\ref{subsec:res_alpha}). Varying the weights alone also changes the modal class of a different set of countries (eight, among them Kazakhstan, Poland and Qatar) whereas thresholds and profiles alone change only two.

\subsection{Concentration of the weight distribution}
\label{subsec:res_alpha}

\begin{figure}[!htbp]
\centering
\includegraphics[width=0.85\textwidth]{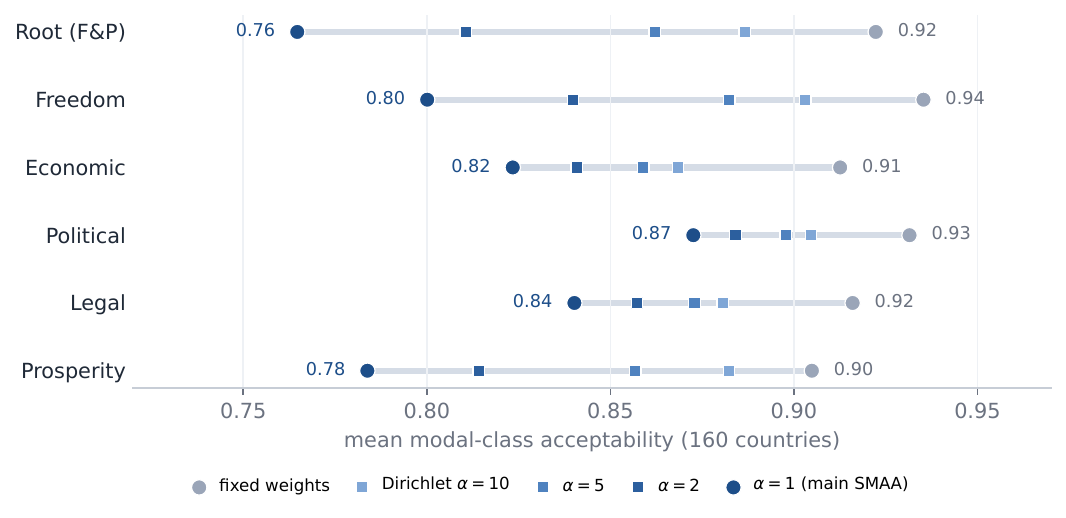}
\caption{Mean modal-class acceptability at each node with fixed weights, with hierarchical Dirichlet weights with $\alpha=10$, 5 and 2, and in the main SMAA analysis ($\alpha=1$).}
\label{fig:robustness}
\end{figure}

With $\alpha=1$, the main analysis treats any split of the weights as equally plausible: a Freedom/Prosperity split of 0.15/0.85 is as likely as 0.50/0.50.  Table~\ref{tab:alpha} and Figure~\ref{fig:robustness} show what happens when partial information concentrates the weights around the equal split. As the Dirichlet concentration increases, the 10th--90th percentile band of the Freedom weight narrows from 0.10--0.90 ($\alpha=1$) to 0.36--0.64 ($\alpha=10$), and the mean modal acceptability at the root rises monotonically from 0.76 to 0.89, approaching the value with fixed weights (0.92). The number of countries with a modal acceptability below 0.6 falls from 26 to 11, and the number of modal-class changes from six to two, as with fixed weights. The pattern is the same at every node. Because the relative importance of the dimensions of a composite indicator is a normative choice, a robustness figure is only meaningful together with the range of weights considered admissible: the same data and model give a mean modal acceptability of 0.92 or 0.76 depending on that range.

\begin{table}[!htbp]
\centering
\caption{Concentration of the hierarchical Dirichlet distribution. $\Delta$: countries whose modal class at the root differs from the baseline; $<0.6$ and $=1$: countries whose modal acceptability at the root is below 0.6 or equal to 1.}
\label{tab:alpha}
\small
\begin{adjustbox}{max width=\textwidth}\begin{tabular}{lcccccccc}
\toprule
 & Freedom weight & \multicolumn{4}{c}{Mean modal acceptability} & & & \\
\cmidrule(lr){3-6}
$\alpha$ & (P10--P90) & Root & Freedom & Prosperity & Lowest node & $\Delta$ & $<0.6$ & $=1$ \\
\midrule
$\infty$ (fixed weights) & 0.50--0.50 & 0.92 & 0.94 & 0.90 & 0.90 & 2 & 11 & 73 \\
10 & 0.36--0.64 & 0.89 & 0.90 & 0.88 & 0.87 & 2 & 11 & 17 \\
5 & 0.30--0.70 & 0.86 & 0.88 & 0.86 & 0.86 & 3 & 13 & 11 \\
2 & 0.20--0.80 & 0.81 & 0.84 & 0.81 & 0.81 & 3 & 19 & 3 \\
1 (main SMAA) & 0.10--0.90 & 0.76 & 0.80 & 0.78 & 0.76 & 6 & 26 & 3 \\
\bottomrule
\end{tabular}
\end{adjustbox}
\end{table}

\subsection{Activation of the discordance principle}
\label{subsec:res_discordance}

Table~\ref{tab:discordance} reports how often the discordance principle is used. In the baseline, discordance is active (at least one criterion with $d_t>\Cr$) in 48\% of the country--profile comparisons at the root, and 30\% end in a full veto ($\sigma_r=0$ although $\Cr>0$), mostly against the upper profile. Most of these comparisons, however, would already fail on concordance. Discordance is decisive (the concordance passes the cutting level but the credibility does not) in 12 of the 233 root comparisons that pass on concordance (5\%), and in 7\% of them in the main SMAA analysis. The 12 decisive comparisons of the baseline involve 12 different countries (Botswana, Cambodia, Croatia, El Salvador, Fiji, Laos, Oman, Qatar, the Russian Federation, Saudi Arabia, Slovakia and Suriname), each of which is assigned one class lower than the concordance alone would indicate. These are countries with very low scores on a few indicators---Saudi Arabia and Qatar, for instance, score below 12 on elections, political rights and legislative constraints---that are compensated in the concordance but not in the credibility (see the case of Saudi Arabia in Section~\ref{subsec:cases}). Discordance thus changes the class of few countries, all of them with markedly uneven profiles.

\begin{table}[!htbp]
\centering
\caption{Activation of the discordance principle by node. Active: comparisons with at least one $d_t>\mathcal{C}_r$; full veto: $\sigma_r=0$ although $\mathcal{C}_r>0$ (both as a percentage of all country--profile comparisons in the baseline). Decisive: comparisons with $\mathcal{C}_r\ge\lambda_r$ but $\sigma_r<\lambda_r$ (baseline count over the comparisons passing on concordance, and percentage in the baseline and in the main SMAA analysis).}
\label{tab:discordance}
\small
\begin{adjustbox}{max width=\textwidth}\begin{tabular}{lccccc}
\toprule
 & \multicolumn{3}{c}{Baseline} & \multicolumn{2}{c}{Decisive (\%)} \\
\cmidrule(lr){2-4}\cmidrule(lr){5-6}
Node & Active (\%) & Full veto (\%) & Decisive & Baseline & SMAA \\
\midrule
Root (F\&P) & 48.3 & 29.6 & 12 / 233 & 5.2 & 7.4 \\
Freedom & 58.1 & 26.5 & 31 / 220 & 14.1 & 15.8 \\
Economic & 54.6 & 11.7 & 40 / 251 & 15.9 & 14.1 \\
Political & 47.3 & 9.0 & 48 / 301 & 15.9 & 9.7 \\
Legal & 60.6 & 2.7 & 28 / 211 & 13.3 & 9.6 \\
Prosperity & 41.9 & 5.8 & 10 / 273 & 3.7 & 6.6 \\
\bottomrule
\end{tabular}
\end{adjustbox}
\end{table}

At the Freedom sub-indices, discordance is decisive in 13--16\% of the comparisons passing on concordance, about three times as often as at the root. This difference stems from the hierarchical credibility index \eqref{eq_credibility}: the partial discordances, which range in $[0,1]$, are compared with a node concordance that cannot exceed the weight mass of the node, $W_r=1/6$ at each sub-index. The activation condition $d_t>\Cr$ is therefore met at smaller gaps below the profile than at the root---with the baseline thresholds, gaps of 10 to 12 points suffice at a sub-index, whereas at the root a criterion must be about 32 points below the profile to become active when $\Cr=0.75$---and the attenuation factor $(1-d_t)/(1-\Cr)$ is close to $1-d_t$ when $\Cr$ is small. With the credibility index \eqref{eq_credibility}, classes at Freedom and its sub-indices are thus more sensitive to discordance than the class at the root, a feature to keep in mind when sub-index classes are interpreted (Section~\ref{subsec:cases}).

To test this effect, an additional experiment replaces the credibility index \eqref{eq_credibility} with a normalised version, in which the partial discordances are compared with the concordance expressed as a share of the weight mass of the node, $\tilde{\mathcal{C}}_r=\Cr/W_r\in[0,1]$:
\begin{equation}
\label{eq_credibility_norm}
\tilde\sigma_r(a_i,b_h)=\Cr(a_i,b_h)\prod_{\substack{t\in E(g_r)\\ d_t(a_i,b_h)>\tilde{\mathcal{C}}_r(a_i,b_h)}}\frac{1-d_t(a_i,b_h)}{1-\tilde{\mathcal{C}}_r(a_i,b_h)} ,
\end{equation}
with the same cutting levels $\lambda_r=\bar\lambda W_r$. Under \eqref{eq_credibility_norm}, the activation condition and the attenuation factor at each node are those of ELECTRE TRI-B applied to the criteria of the node with their weights rescaled to sum to one, so that they no longer depend on the weight mass of the node; at the root, $W_r=1$ and the two indices coincide. The baseline, the fixed-weights scenario, the runs with $\alpha\in\{2,5,10\}$ and the main SMAA analysis were repeated with \eqref{eq_credibility_norm} on the same parameter draws (Tables~\ref{tab:normalized} and~\ref{tab:normalized_alpha}).

\begin{table}[!htbp]
\centering
\caption{Discordance with the original \eqref{eq_credibility} and the normalised \eqref{eq_credibility_norm} credibility indices (relation O3, pessimistic rule): decisive discordance as a percentage of the comparisons passing on concordance, in the baseline and in the main SMAA analysis, and $\Delta$, the number of countries whose baseline class differs between the two indices.}
\label{tab:normalized}
\small
\begin{adjustbox}{max width=\textwidth}\begin{tabular}{lccccc}
\toprule
 & \multicolumn{3}{c}{Baseline} & \multicolumn{2}{c}{Main SMAA} \\
\cmidrule(lr){2-4}\cmidrule(lr){5-6}
 & \multicolumn{2}{c}{Decisive (\%)} & & \multicolumn{2}{c}{Decisive (\%)} \\
\cmidrule(lr){2-3}\cmidrule(lr){5-6}
Node & Original & Normalised & $\Delta$ & Original & Normalised \\
\midrule
Root (F\&P) & 5.2 & 5.2 & 0 & 7.4 & 7.4 \\
Freedom & 14.1 & 3.6 & 23 & 15.8 & 4.5 \\
Economic & 15.9 & 0.4 & 39 & 14.1 & 2.8 \\
Political & 15.9 & 2.7 & 38 & 9.7 & 1.9 \\
Legal & 13.3 & 0.0 & 28 & 9.6 & 0.4 \\
Prosperity & 3.7 & 0.7 & 8 & 6.6 & 1.3 \\
\bottomrule
\end{tabular}
\end{adjustbox}
\end{table}

\begin{table}[!htbp]
\centering
\caption{Mean modal-class acceptability at each node with the original \eqref{eq_credibility} and the normalised \eqref{eq_credibility_norm} credibility indices (relation O3, pessimistic rule): fixed weights, hierarchical Dirichlet weights with $\alpha=10$, 5 and 2, and the main SMAA analysis ($\alpha=1$).}
\label{tab:normalized_alpha}
\small
\begin{adjustbox}{max width=\textwidth}\begin{tabular}{lcccccc}
\toprule
 & \multicolumn{6}{c}{Mean modal acceptability} \\
\cmidrule(lr){2-7}
$\alpha$ & Root & Freedom & Economic & Political & Legal & Prosperity \\
\midrule
\multicolumn{7}{l}{\textit{Original index}} \\
$\infty$ (fixed weights) & 0.92 & 0.94 & 0.91 & 0.93 & 0.92 & 0.90 \\
10 & 0.89 & 0.90 & 0.87 & 0.90 & 0.88 & 0.88 \\
5 & 0.86 & 0.88 & 0.86 & 0.90 & 0.87 & 0.86 \\
2 & 0.81 & 0.84 & 0.84 & 0.88 & 0.86 & 0.81 \\
1 (main SMAA) & 0.76 & 0.80 & 0.82 & 0.87 & 0.84 & 0.78 \\
\addlinespace
\multicolumn{7}{l}{\textit{Normalised index}} \\
$\infty$ (fixed weights) & 0.92 & 0.90 & 0.92 & 0.92 & 0.90 & 0.90 \\
10 & 0.89 & 0.85 & 0.78 & 0.82 & 0.82 & 0.87 \\
5 & 0.86 & 0.83 & 0.78 & 0.82 & 0.81 & 0.84 \\
2 & 0.81 & 0.78 & 0.75 & 0.81 & 0.79 & 0.79 \\
1 (main SMAA) & 0.76 & 0.73 & 0.72 & 0.79 & 0.75 & 0.75 \\
\bottomrule
\end{tabular}
\end{adjustbox}
\end{table}

The classes at the root are unchanged. At the intermediate nodes, discordance becomes rarely decisive: 0--4\% of the baseline comparisons passing on concordance, against 4--16\% with the original index. Between 8 and 39 countries per node move to a higher baseline class, and none to a lower one; among them are Brazil at the Economic sub-index (from Class~2 to Class~3) and Mexico at the Political sub-index (from Class~1 to Class~2), discussed in Section~\ref{subsec:cases}. Table~\ref{tab:normalized_alpha} shows the effect on robustness. With fixed weights, the mean modal acceptability changes little: from 0.94 to 0.90 at Freedom, and by at most 0.02 at the other nodes. As soon as the weights vary, however, it is lower with the normalised index at every intermediate node, and most of the difference already appears with the most concentrated distribution: from fixed weights to $\alpha=10$, it falls by 0.08--0.14 at the sub-indices with the normalised index, against 0.03--0.04 with the original index. In the main SMAA analysis, it falls from 0.78 to 0.75 at Prosperity and from 0.82 to 0.72 at Economic, and the number of countries with a modal acceptability below 0.6 at the three sub-indices roughly triples, from 12--18 to 40--57. With equal weights, a comparison in which three of the four criteria of a sub-index fully agree reaches exactly the cutting level. With the original index, the discordance of the fourth criterion often decides such comparisons whatever the weights, as a strong veto does at the root (Section~\ref{subsec:res_veto}); with the normalised index, they are decided by the concordance, and therefore by small changes in the weights. The robustness of the intermediate nodes under the original index thus partly reflects the more frequent activation of discordance at these nodes. With the normalised index, the coherence violations of the first type described in Section~\ref{subsec:alt_rules} disappear at the root in the main SMAA analysis (from 0.91\% of the assignments above the highest class of the subcriteria to none), and only those of the second type remain (0.12\% below the lowest class).

\subsection{Strength of the veto}
\label{subsec:res_veto}

\begin{figure}[!htbp]
\centering
\includegraphics[width=0.95\textwidth]{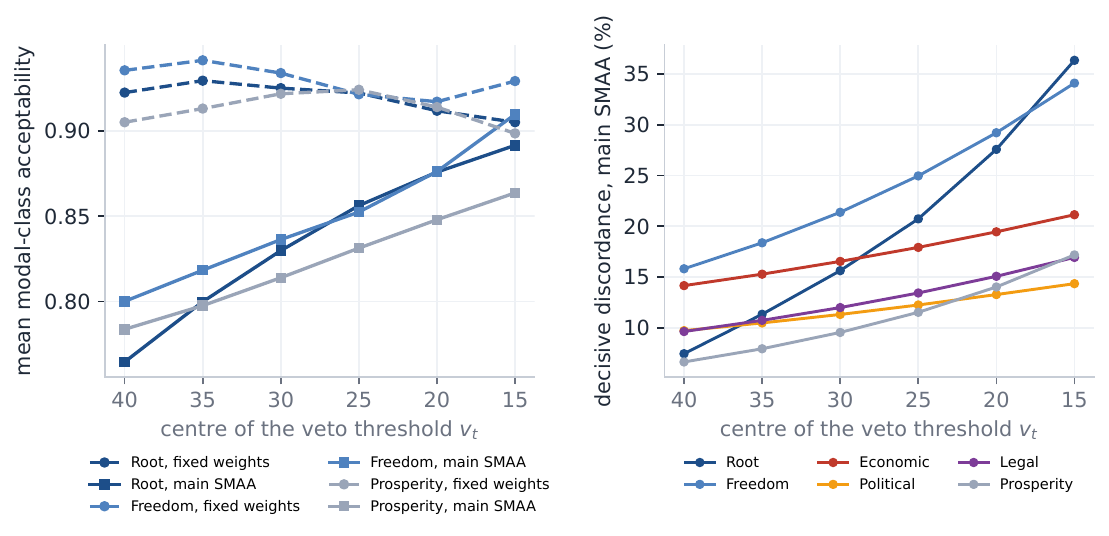}
\caption{Strength of the veto: mean modal-class acceptability at the root, Freedom and Prosperity with fixed weights and in the main SMAA analysis (left), and share of the comparisons passing on concordance in which discordance is decisive in the main SMAA analysis, by node (right), as the centre of the veto threshold decreases.}
\label{fig:veto}
\end{figure}

The veto threshold sets how large a gap on a single indicator must be to weaken or block an outranking. Table~\ref{tab:veto} and Figure~\ref{fig:veto} report the results when its centre is lowered from 40 to 15 in steps of five points, with the same sampling width and the same draws of all other parameters. A stronger veto moves countries down: in the baseline, Class~1 at the root grows from 35 to 67 countries, and 61 countries change their root class between the two extremes. Discordance becomes decisive in 32\% of the root comparisons that pass on concordance with $v_t=15$, against 5\% with $v_t=40$. The increase is much steeper at the root than at the sub-indices (from 13--16\% to 20--21\%), and as the veto becomes stronger discordance becomes decisive at the root as often as, and then more often than, at the sub-indices: with the baseline thresholds and $v_t=20$, a gap of about 8 points activates a criterion at a sub-index and about 17 points at the root, against 10--12 and 32 points with $v_t=40$, so that the difference between levels discussed in Section~\ref{subsec:res_discordance} largely disappears.

\begin{table}[!htbp]
\centering
\caption{Strength of the veto. $v_t$: baseline value and SMAA sampling interval; baseline classes at the root; $\Delta$: countries whose baseline root class differs from the main model ($v_t=40$); decisive: share of the baseline comparisons passing on concordance in which discordance is decisive (root, and range over the Freedom sub-indices); mean modal acceptability at the root with fixed weights and in the main SMAA analysis, and their difference; $<0.6$: countries with modal acceptability below 0.6 at the root in the main SMAA analysis. Differences are computed from unrounded values.}
\label{tab:veto}
\small
\setlength{\tabcolsep}{3.5pt}
\begin{adjustbox}{max width=\textwidth}\begin{tabular}{llccccccccccc}
\toprule
 & & \multicolumn{4}{c}{Baseline classes (root)} & & \multicolumn{2}{c}{Decisive (\%)} & \multicolumn{3}{c}{Mean modal acceptability} & \\
\cmidrule(lr){3-6}\cmidrule(lr){8-9}\cmidrule(lr){10-12}
$v_t$ & Sampling & $C_1$ & $C_2$ & $C_3$ & $C_4$ & $\Delta$ & Root & Sub-indices & Fixed $w$ & SMAA & Difference & $<0.6$ \\
\midrule
40 & $U(35,45)$ & 35 & 59 & 36 & 30 & 0 & 5 & 13--16 & 0.92 & 0.76 & 0.16 & 26 \\
35 & $U(30,40)$ & 39 & 56 & 35 & 30 & 5 & 7 & 14--17 & 0.93 & 0.80 & 0.13 & 20 \\
30 & $U(25,35)$ & 43 & 55 & 33 & 29 & 13 & 11 & 15--18 & 0.92 & 0.83 & 0.10 & 18 \\
25 & $U(20,30)$ & 49 & 53 & 29 & 29 & 23 & 15 & 16--19 & 0.92 & 0.86 & 0.07 & 15 \\
20 & $U(15,25)$ & 55 & 53 & 27 & 25 & 39 & 22 & 18--19 & 0.91 & 0.88 & 0.04 & 12 \\
15 & $U(10,20)$ & 67 & 49 & 22 & 22 & 61 & 32 & 20--21 & 0.90 & 0.89 & 0.01 & 12 \\
\bottomrule
\end{tabular}
\end{adjustbox}
\end{table}

The main effect, however, concerns the role of the weights. With fixed weights, the robustness at the root hardly changes with the veto (0.90--0.93). In the main analysis, it increases steadily as the veto becomes stronger, from 0.76 to 0.89, so that the loss of robustness attributable to the weights---the difference between the two scenarios---shrinks from 0.16 to 0.01 at the root, and decreases monotonically at every node. The number of countries with a modal acceptability below 0.6 in the main analysis falls from 26 to 12. The mechanism is the one observed for Saudi Arabia in Section~\ref{subsec:cases}: an assignment decided by a veto depends on the weakest indicators of the country, not on how the weights are distributed among its strong ones. 
The veto threshold therefore sets how much compensation is admissible, and it should be justified and reported together with the weights.

\subsection{Cutting level}
\label{subsec:res_lambda}

The base cutting level was kept fixed in the SMAA analyses. Table~\ref{tab:sweep} reports the distribution at the root, Freedom and Prosperity for $\bar\lambda$ between 0.60 and 0.90 with the baseline parameters. As expected under the pessimistic rule, a higher cutting level never improves a class: at the root, Class~1 grows from 22 countries ($\bar\lambda=0.60$) to 64 ($\bar\lambda=0.90$) and Class~4 shrinks from 36 to 21. The response is uneven, because with equal weights within each node the concordance moves in discrete steps and a change in $\bar\lambda$ matters mostly when it crosses one of them. At Prosperity, for instance, both 0.75 and 0.80 require five of the six criteria, and Class~1 barely changes (19 and 21 countries), whereas 0.85 requires all six and Class~1 almost doubles (41). At Freedom, 0.70 and 0.75 both require nine of the twelve indicators (50 and 51 countries in Class~1), whereas the step from 0.75 to 0.80 raises the requirement to ten and moves seven more countries into Class~1.

\begin{table}[!htbp]
\centering
\caption{Classification at the root, Freedom and Prosperity for different base cutting levels $\bar\lambda$ (baseline parameters; number of countries per class).}
\label{tab:sweep}
\small
\setlength{\tabcolsep}{4.5pt}
\begin{adjustbox}{max width=\textwidth}\begin{tabular}{lcccccccccccc}
\toprule
 & \multicolumn{4}{c}{Root} & \multicolumn{4}{c}{Freedom} & \multicolumn{4}{c}{Prosperity} \\
\cmidrule(lr){2-5}\cmidrule(lr){6-9}\cmidrule(lr){10-13}
$\bar\lambda$ & $C_1$ & $C_2$ & $C_3$ & $C_4$ & $C_1$ & $C_2$ & $C_3$ & $C_4$ & $C_1$ & $C_2$ & $C_3$ & $C_4$ \\
\midrule
0.60 & 22 & 58 & 44 & 36 & 44 & 52 & 31 & 33 & 10 & 53 & 53 & 44 \\
0.65 & 24 & 60 & 41 & 35 & 46 & 53 & 32 & 29 & 12 & 54 & 52 & 42 \\
0.70 & 26 & 64 & 37 & 33 & 50 & 54 & 30 & 26 & 18 & 53 & 51 & 38 \\
0.75 & 35 & 59 & 36 & 30 & 51 & 55 & 28 & 26 & 19 & 56 & 48 & 37 \\
0.80 & 41 & 61 & 31 & 27 & 58 & 52 & 29 & 21 & 21 & 58 & 45 & 36 \\
0.85 & 50 & 58 & 29 & 23 & 64 & 50 & 26 & 20 & 41 & 56 & 35 & 28 \\
0.90 & 64 & 53 & 22 & 21 & 66 & 51 & 24 & 19 & 42 & 57 & 33 & 28 \\
\bottomrule
\end{tabular}
\end{adjustbox}
\end{table}

\subsection{Illustrative cases}
\label{subsec:cases}

Table~\ref{tab:typology} shows that most countries have different classes in different branches. Only 32 countries have the same class in all four branches; 68 have classes that differ by one level and 60 by two or more levels. Homogeneous countries are robust almost by construction: their mean modal acceptability at the root is 0.94 in the main analysis and 1.00 with fixed weights, and none of them falls below 0.6. Uneven and polarised countries, by contrast, are much less robust in the main analysis (0.72--0.73, against 0.89--0.92 with fixed weights), and they account for all 26 countries with a modal acceptability below 0.6 and for all 12 countries whose root class is decided by discordance (nine of them polarised). A stable root does not imply a homogeneous profile: 43 of the 60 polarised countries have a root acceptability of at least 0.9 with fixed weights.

\begin{table}[!htbp]
\centering
\caption{Typology of national profiles: countries grouped by the spread of their baseline classes across the four branches (Economic, Political, Legal, Prosperity), i.e.\ the difference between their highest and lowest branch class, with the robustness of their root assignment and the number of countries whose root class is decided by discordance in the baseline.}
\label{tab:typology}
\small
\setlength{\tabcolsep}{4pt}
\begin{adjustbox}{max width=\textwidth}\begin{tabular}{lccccccc}
\toprule
 & & \multicolumn{3}{c}{Root modal acceptability, SMAA} & \multicolumn{2}{c}{Mean} & Decisive \\
\cmidrule(lr){3-5}\cmidrule(lr){6-7}
Profile & $n$ & $\ge0.9$ & $0.6$--$0.9$ & $<0.6$ & Fixed $w$ & SMAA & discordance \\
\midrule
Homogeneous (spread 0) & 32 & 24 & 8 & 0 & 1.00 & 0.94 & 0 \\
Uneven (spread 1) & 68 & 5 & 47 & 16 & 0.89 & 0.72 & 3 \\
Polarised (spread $\ge2$) & 60 & 2 & 48 & 10 & 0.92 & 0.73 & 9 \\
\midrule
All countries & 160 & 31 & 103 & 26 & 0.92 & 0.76 & 12 \\
\bottomrule
\end{tabular}
\end{adjustbox}
\end{table}

\begin{figure}[!htbp]
\centering
\includegraphics[width=\textwidth]{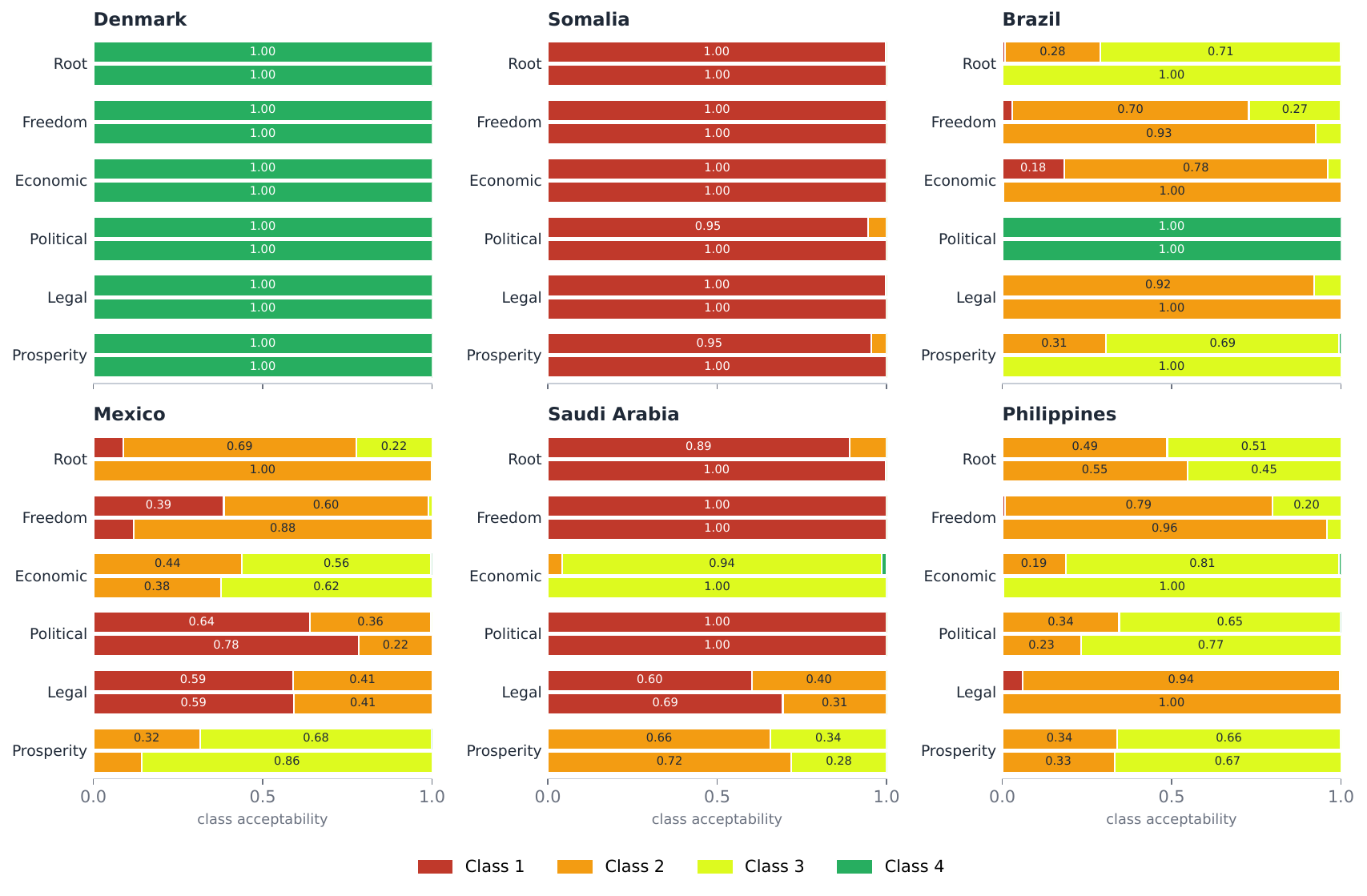}
\caption{Illustrative cases: class acceptability at each node in the main SMAA analysis (upper bar of each pair) and with fixed weights (lower bar).}
\label{fig:cases}
\end{figure}

Six cases are examined (Table~\ref{tab:cases} and Figure~\ref{fig:cases}): Denmark and Somalia, the homogeneous profiles with the highest acceptability at the top and at the bottom of the scale; Brazil and Mexico, two large economies with polarised profiles of opposite sign and a stable root when the weights are fixed; Saudi Arabia, the country whose root assignment is most often decided by discordance; and the Philippines, the country in the middle of the scale among the four whose modal class differs between the main analysis and the fixed-weights scenario.

\begin{table}[!htbp]
\centering
\caption{Illustrative cases: baseline class at each node and modal acceptability at the root with fixed weights and in the main SMAA analysis.}
\label{tab:cases}
\small
\setlength{\tabcolsep}{4.5pt}
\begin{adjustbox}{max width=\textwidth}\begin{tabular}{llcccccccc}
\toprule
 & & \multicolumn{6}{c}{Baseline class} & \multicolumn{2}{c}{Root modal acc.} \\
\cmidrule(lr){3-8}\cmidrule(lr){9-10}
Country & Type & Root & Free. & Econ. & Polit. & Legal & Prosp. & Fixed $w$ & SMAA \\
\midrule
Denmark & Homogeneous & 4 & 4 & 4 & 4 & 4 & 4 & 1.00 & 1.00 \\
Somalia & Homogeneous & 1 & 1 & 1 & 1 & 1 & 1 & 1.00 & 1.00 \\
Brazil & Polarised & 3 & 2 & 2 & 4 & 2 & 3 & 1.00 & 0.71 \\
Mexico & Polarised & 2 & 2 & 3 & 1 & 1 & 3 & 1.00 & 0.69 \\
Saudi Arabia & Veto at the root & 1 & 1 & 3 & 1 & 1 & 2 & 1.00 & 0.89 \\
Philippines & Weight-dependent & 2 & 2 & 3 & 3 & 2 & 3 & 0.55 & 0.51 \\
\bottomrule
\end{tabular}
\end{adjustbox}
\end{table}

Denmark scores above 80 on all 18 indicators and is in Class~4 at every node in every run of both scenarios; Somalia is in Class~1 at every node, with acceptability of at least 0.94 everywhere in the main analysis. For such profiles the class is a reliable summary, and the parameters of the model are practically irrelevant.

Brazil is in Class~3 at the root, Class~4 at Political, and Class~2 at Economic, Legal and Freedom: its political indicators are all above 84, whereas investment freedom (35.5), bureaucracy and corruption (43.3) and income equality (47.0) are its weakest scores. Mexico shows the opposite pattern. It is in Class~3 at Economic and Prosperity but in Class~1 at Political and Legal, where legislative constraints on the executive (26.8), clarity of the law (34.3), judicial independence (34.3) and bureaucracy and corruption (37.9) are far below its other scores, and in Class~2 at the root. In both countries the root assignment is stable with fixed weights (1.00 for both) but much less so in the main analysis (0.71 for Brazil and 0.69 for Mexico), because the weights determine how much the strong and weak branches count; the displaced acceptability goes mostly to Class~2 for Brazil and to Classes~1 and~3 for Mexico. Restricting attention to the root would describe both as stable intermediate countries and hide two very different profiles.

The cases also show that the same class at a sub-index can arise for different reasons. At Legal, both countries fail on concordance alone: two of Brazil's four indicators are more than $p_t$ points below the middle profile ($\Cr=0.083<\lambda_r=0.125$), and three of Mexico's are below the lower profile ($\Cr=0.095$). At Brazil's Economic sub-index and Mexico's Political sub-index, by contrast, the concordance reaches exactly the cutting level---three of the four criteria agree---and the class is decided by discordance from a single indicator. Table~\ref{tab:brazil_econ} details the Brazilian case: investment freedom is 24.5 points below $b_2$, so its partial discordance (0.545) exceeds the node concordance (0.125) and reduces the credibility to $0.125\times(1-0.545)/(1-0.125)=0.065$, below the cutting level, and Brazil stays in Class~2. In the same way, Mexico's legislative constraints (13.2 points below $b_1$, $d_t=0.21$) reduce the credibility of its Political sub-index to 0.113 and keep it in Class~1. As noted in Section~\ref{subsec:res_discordance}, discordance can play this role at a sub-index with much smaller gaps than at the root.

\begin{table}[!htbp]
\centering
\caption{Brazil, Economic sub-index against the middle profile $b_2=60$ (baseline): partial concordances, partial discordances and credibility. Bold: active discordance ($d_t>\mathcal{C}_r$).}
\label{tab:brazil_econ}
\small
\begin{adjustbox}{max width=\textwidth}\begin{tabular}{lccccc}
\toprule
Criterion & $g_t(a)$ & $w_t$ & $g_t(b_2)-g_t(a)$ & $c_t$ & $d_t$ \\
\midrule
Property rights & 61.9 & 0.0417 & -1.9 & 1.00 & 0.000 \\
Trade freedom & 79.2 & 0.0417 & -19.2 & 1.00 & 0.000 \\
Investment freedom & 35.5 & 0.0417 & +24.5 & 0.00 & \textbf{0.545} \\
Women's economic freedom & 85.0 & 0.0417 & -25.0 & 1.00 & 0.000 \\
\midrule
\multicolumn{4}{l}{Concordance $\mathcal{C}_r=\sum_t w_t c_t$} & \multicolumn{2}{c}{0.1250} \\
\multicolumn{4}{l}{Credibility $\sigma_r$} & \multicolumn{2}{c}{0.0650} \\
\multicolumn{4}{l}{Cutting level $\lambda_r=0.75\times0.1667$} & \multicolumn{2}{c}{0.1250} \\
\bottomrule
\end{tabular}
\end{adjustbox}
\end{table}

Saudi Arabia scores high on income (85.0), health (89.1) and education (85.8) and is in Class~3 at the Economic sub-index, but it scores 0.0 on elections, 4.5 on legislative constraints and 5.9 on political rights. At the root, its concordance with the lower profile (0.792) exceeds the cutting level (0.75), so a concordance-only test would assign it to Class~2. The gap of 40 points on elections, however, reaches the veto threshold: the partial discordance equals one, the credibility is zero, and the country is assigned to Class~1. Because the veto threshold is sampled between 35 and 45 and the gaps on legislative constraints and political rights are 34--36 points, discordance rejects the outranking of the lower profile in nearly all runs with fixed weights (99.7\%), and the assignment remains robust in the main analysis (0.89 in Class~1). This is the non-compensatory principle at work: strong performance on most dimensions does not offset the near absence of political freedom. Unlike concordance-driven assignments, a veto-driven assignment depends little on the weights.

\begin{figure}[!htbp]
\centering
\includegraphics[width=0.92\textwidth]{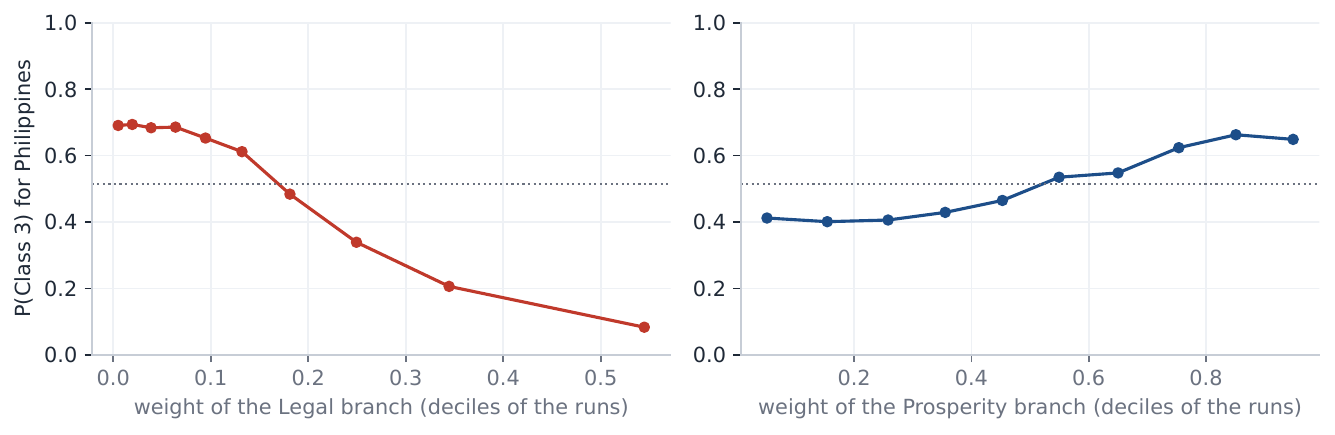}
\caption{Philippines, main SMAA analysis: share of the runs in which the country is in Class~3 at the root, by decile of the weight of the Legal branch (left) and of the Prosperity branch (right). Each point groups 1,000 runs and is placed at their mean branch weight (Monte Carlo standard error at most 0.016). The dotted line is the overall acceptability of Class~3.}
\label{fig:flip}
\end{figure}

The Philippines is assigned to Class~2 in the baseline, has a modal Class~2 with fixed weights (0.546) but a modal Class~3 in the main analysis (0.513). Two mechanisms are at work. With fixed weights, the outcome is decided by the position of the middle profile $b_2$ relative to the indicators on which the country lies just below 60: in the runs in which the Philippines reaches Class~3, $b_2$ is on average 2.8 points lower on opportunities for minorities (55.3), 2.3 points lower on income (53.0), 1.5 points lower on investment freedom (55.5) and 1.1 points lower on security (52.8). With varying weights, the outcome depends mainly on how much weight falls on the Legal branch, which contains the country's two weakest scores (clarity of the law 38.3, bureaucracy and corruption 45.2). In the main analysis, the Philippines is in Class~3 in 63\% of the runs in which the Legal branch receives less than 0.25 of the total weight, in 20\% of those in which it receives between 0.25 and 0.50, and in 8\% of those above 0.50 (Figure~\ref{fig:flip}). Since the weight of each Freedom sub-index is right-skewed under the hierarchical Dirichlet---below 0.25 in three runs out of four---most runs give the Legal branch little weight, and the balance tilts slightly towards Class~3. A similar mechanism explains Comoros, which is in Class~2 in 25\% of the runs in which the Prosperity weight is below 0.25 and in 80\% of those in which it is above 0.75. Changes in modal class between scenarios thus reflect boundary cases whose assignment hinges on the relative importance of the branches where their weak and strong indicators lie, rather than instabilities of the method.

\subsection{Sensitivity to the outranking relation and the assignment rule}
\label{subsec:res_sensitivity}

\begin{figure}[!htbp]
\centering
\includegraphics[width=0.95\textwidth]{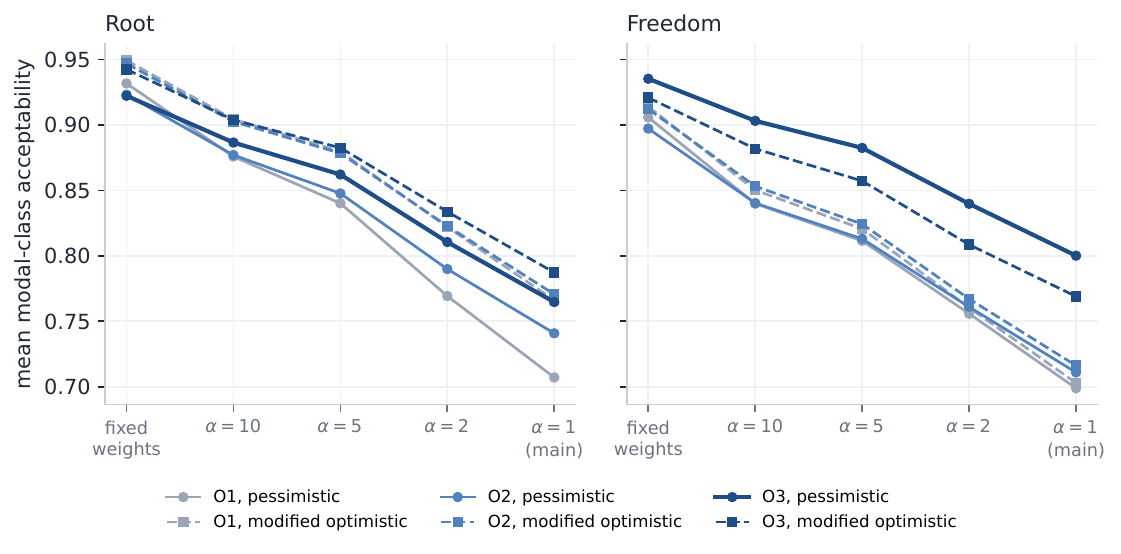}
\caption{Mean modal-class acceptability at the root and at Freedom as the weight uncertainty increases, for each outranking relation and assignment rule (thick line: main model).}
\label{fig:sens_alpha}
\end{figure}

Table~\ref{tab:sensitivity} and Figure~\ref{fig:sens_alpha} summarise the six configurations obtained by combining the three relations with the pessimistic and modified optimistic rules. Under the pessimistic rule, the relation changes the baseline class at the root of few countries. Relation O1 differs from O3 in exactly the 12 countries whose root class is decided by discordance (Section~\ref{subsec:res_discordance}), and O2 in nine of them: the binary veto recovers Botswana, Oman and Saudi Arabia, whose gaps reach the veto threshold, but not the countries whose discordance is only partial. At the sub-indices, by contrast, O1 and O2 almost coincide (at most three countries differ at any node), whereas O3 differs from both in 28 to 40 countries per sub-index, in line with the lower activation threshold of the credibility index at intermediate nodes.

\begin{table}[!htbp]
\centering
\caption{Sensitivity to the outranking relation and the assignment rule (root node). Baseline classes: number of countries per class; $\Delta$: countries whose baseline class differs from the main model ($^\ast$); mean modal acceptability with fixed weights, with $\alpha=10$, and in the main SMAA analysis; $<0.6$: countries with modal acceptability below 0.6 in the main SMAA analysis; out of bounds: share of the root assignments of the main SMAA analysis that lie outside the range of the classes at Freedom and Prosperity.}
\label{tab:sensitivity}
\small
\setlength{\tabcolsep}{3.2pt}
\begin{adjustbox}{max width=\textwidth}\begin{tabular}{llcccccccccc}
\toprule
 & & \multicolumn{4}{c}{Baseline classes} & & \multicolumn{3}{c}{Mean modal acceptability} & & Out of \\
\cmidrule(lr){3-6}\cmidrule(lr){8-10}
Relation & Rule & $C_1$ & $C_2$ & $C_3$ & $C_4$ & $\Delta$ & Fixed $w$ & $\alpha=10$ & SMAA & $<0.6$ & bounds (\%) \\
\midrule
O1 (concordance) & pessimistic & 29 & 61 & 38 & 32 & 12 & 0.93 & 0.88 & 0.71 & 53 & 0 \\
 & mod.\ optimistic & 1 & 34 & 76 & 49 & 97 & 0.95 & 0.90 & 0.77 & 27 & 0 \\
\addlinespace
O2 (binary veto) & pessimistic & 30 & 62 & 36 & 32 & 9 & 0.92 & 0.88 & 0.74 & 34 & 0 \\
 & mod.\ optimistic & 1 & 34 & 76 & 49 & 97 & 0.95 & 0.90 & 0.77 & 28 & 0 \\
\addlinespace
O3 (credibility) & pessimistic$^\ast$ & 35 & 59 & 36 & 30 & 0 & 0.92 & 0.89 & 0.76 & 26 & 0.91 \\
 & mod.\ optimistic & 1 & 31 & 79 & 49 & 100 & 0.94 & 0.90 & 0.79 & 25 & 0.004 \\
\bottomrule
\end{tabular}
\end{adjustbox}
\end{table}

The qualitative robustness results do not depend on the configuration. In all six, the mean modal acceptability falls at every node when the weights vary, and it decreases monotonically with the dispersion of the Dirichlet distribution at every node (Figure~\ref{fig:sens_alpha} for the root and Freedom; the other nodes follow the same pattern; see also Table~\ref{tab:sens_nodes} in~\ref{app:sensitivity}). The levels differ: under the pessimistic rule, the credibility-based relation is the most robust in the main analysis (0.76 at the root, against 0.74 for O2 and 0.71 for O1, with 26, 34 and 53 countries below 0.6), and the difference is larger at Freedom and at the sub-indices (0.80--0.87 under O3, 0.70--0.79 under O1 and O2). This is consistent with the case of Saudi Arabia: assignments decided by discordance depend little on the weights. At the root, the modified optimistic rule is slightly more robust than the pessimistic one under every relation.

Coherence behaves as the theory predicts. Under O1 and O2, no assignment in any run lies outside the range of the classes at the direct subcriteria, which also serves as a check of the implementation. Under O3 with the pessimistic rule, the baseline is coherent, but 0.91\% of the root assignments in the main analysis and 0.63\% with fixed weights are above the highest class at Freedom and Prosperity, involving 119 and 30 countries in at least one run; at Freedom the share is below 0.1\% (Table~\ref{tab:coherence}). All the violations at the root are of the first type described in Section~\ref{subsec:alt_rules}: a discordance that blocks the outranking at Freedom or Prosperity is not active at the root. Under the modified optimistic rule, assignments below the lowest class are excluded by construction, and those above the highest class concern at most 0.01\% of the assignments. The modification itself is rarely needed: it changes the optimistic class in 0.3--1.3\% of the root assignments and in at most 0.2\% of those at Freedom. Coherence violations are thus rare and do not affect the conclusions, but they are not excluded by the model, and they should be checked when the credibility index is used in a hierarchy.

The difference between the two rules is, however, substantial for individual countries. In the baseline, the pessimistic and modified optimistic classes at the root differ for 100 of the 160 countries, by two classes for 15 of them, and the optimistic rule places a single country in Class~1. With $\bar\lambda=0.75$, incomparability with the profiles is common: a country that does not reach the cutting level against a profile is often not outranked by it either. Table~\ref{tab:incomparability} shows that the gap grows with the heterogeneity of the national profile. It occurs in about a third of the runs for homogeneous countries, in more than half for uneven ones and in three quarters for polarised ones, whose mean gap approaches one class. Among the illustrative cases, Denmark has the same class under both rules at every node; the root class of Brazil is Class~3 under both rules, but its Freedom class ranges from Class~2 to Class~4; Mexico ranges from Class~2 to Class~3 at the root; and Saudi Arabia from Class~1 to Class~3. Saudi Arabia illustrates incomparability clearly: the veto on elections prevents it from outranking the lower profiles, but these profiles are not preferred to it either, because it outperforms them on most criteria. The pessimistic class is therefore a conservative summary, and the interval between the two rules is a direct indicator of how much a country's profile conflicts with the boundary profiles.

\begin{table}[!htbp]
\centering
\caption{Difference between the pessimistic and modified optimistic classes at the root (relation O3) by type of national profile (Table~\ref{tab:typology}). Baseline: countries whose classes differ ($>0$) and differ by two classes ($=2$); share of runs in which the classes differ; mean width of the interval, in classes.}
\label{tab:incomparability}
\small
\begin{adjustbox}{max width=\textwidth}\begin{tabular}{lcccccc}
\toprule
 & & \multicolumn{2}{c}{Baseline} & \multicolumn{2}{c}{Share of runs} & Mean width \\
\cmidrule(lr){3-4}\cmidrule(lr){5-6}
Profile type & $n$ & range $>0$ & range $=2$ & Fixed $w$ & SMAA & SMAA \\
\midrule
Homogeneous (spread 0) & 32 & 12 & 0 & 0.37 & 0.34 & 0.38 \\
Uneven (spread 1) & 68 & 39 & 9 & 0.53 & 0.55 & 0.66 \\
Polarised (spread $\ge2$) & 60 & 49 & 6 & 0.79 & 0.74 & 0.93 \\
\midrule
All countries & 160 & 100 & 15 & 0.60 & 0.58 & 0.70 \\
\bottomrule
\end{tabular}
\end{adjustbox}
\end{table}

\section{Discussion}
\label{sec:discussion}

\subsection{Implications for MCDA practice and composite indicators}

The results yield five practical messages.

\emph{The class alone hides its stability.} A deterministic class is a useful reference but not a measure of confidence. Countries in the same baseline class range from unit acceptability to almost even splits, so we recommend reporting the modal class together with its acceptability for each alternative and relevant node---for instance, ``Class~3 (0.71)'' for Brazil at the root in the main analysis, instead of just ``Class~3''.

\emph{Acceptability is a screening device.} Some fragile assignments can be flagged with limited information: every country whose modal class changes in the main analysis already has a modal acceptability below 0.6 when only the thresholds and profiles vary. This screening is partial, however: 15 of the 26 countries below 0.6 in the main analysis are not flagged in this way. Acceptability in the main analysis directs preference elicitation to the genuinely ambiguous cases (here Azerbaijan, Comoros, Congo, Djibouti, Kazakhstan, Madagascar, Mauritania, the Philippines and Poland), where additional information on weights or profiles has the largest effect.

\emph{Robustness depends on the node.} A stable root assignment may hide polarised intermediate assignments, as in Brazil and Mexico, and Table~\ref{tab:typology} shows that such profiles are common. These sub-indices are natural policy targets, and the per-node acceptability indicates whether a weak sub-index is a robust diagnosis or an artefact of particular parameter values.

\emph{Robustness depends on how much weight uncertainty is admitted, and on how strong the veto is.} With the veto threshold of the main model, the loss of robustness is driven mostly by the weights and by the dispersion of their distribution (Sections~\ref{subsec:res_sources} and~\ref{subsec:res_alpha}), and this dependence fades as the veto becomes stronger (Section~\ref{subsec:res_veto}). Uniform sampling on the simplex at every node ($\alpha=1$) is a common default in SMAA, but in a hierarchy it implies extreme splits with high probability. The weight distribution should be justified as part of the model---for instance, by eliciting bounds on the relative importance of the branches---and robustness should be reported for more than one level of weight uncertainty and of veto strength.

\emph{The pessimistic class is a lower bound.} For most countries, the pessimistic and modified optimistic classes differ at the root (Section~\ref{subsec:res_sensitivity}), and the difference is largest for countries with polarised profiles. Reporting both classes, or the pessimistic class together with the frequency with which the two differ, distinguishes countries whose class is uniformly supported from countries whose class depends on how incomparability with the profiles is resolved.

\subsection{The role of discordance}

The discordance principle is active in about half of the comparisons but decisive in a small share of them at the root. Its effect is nonetheless substantive: it concerns exactly the countries with one or more very poor indicators, for which the non-compensatory character of ELECTRE matters most, and it explains why some countries that are strong on most dimensions are not assigned to higher classes. When classes at intermediate nodes are interpreted, it should be borne in mind that, in the hierarchical credibility index, discordance is compared with a concordance bounded by the weight mass of the node, so that a single weak indicator can determine the class of a sub-index more easily than the class at the root, as illustrated by Brazil's Economic and Mexico's Political sub-indices. Normalising the concordance at each node removes this effect but makes the classes of the intermediate nodes more dependent on the weights, so that the choice between the two credibility indices is itself a modelling decision. The analysis of the veto strength adds that the share of assignments decided by discordance is a design choice: lowering the veto threshold from 40 to 15 raises it from 5\% to 32\% at the root, and turns a classification driven mostly by concordance into an almost conjunctive one. The comparison with relations O1 and O2 confirms this interpretation: at the root, the three relations differ only for the countries with decisive discordance, whereas at the sub-indices the credibility index changes the class of many more countries than the binary veto. The price of the credibility index is that the coherence properties of the hierarchical model are no longer guaranteed; in this application, violations are rare and absent from the baseline, but they should be monitored.

\subsection{Setting node-specific cutting levels}

The cutting levels were derived from a common base level, $\lambda_r=0.75\,W_r$. Analysts may wish to require more or less consensus in different parts of the hierarchy. Four precautions follow from the results:
\begin{enumerate}
\item the cutting level of each node should be set as a fraction $\bar\lambda_r\in[0.5,1]$ of the weight mass of the node, never as an absolute value, since the concordance of a sub-index cannot exceed $W_r$; when the weights are sampled, $\lambda_r=\bar\lambda_r W_r$ must be recomputed in each run; moreover, the coherence between the outranking at a node and at its subcriteria requires the cutting levels to be additive across the hierarchy \citep{corrente2016multiple}, which restricts the choice of different fractions at different levels;
\item with equally weighted criteria, the concordance moves in steps, so $\bar\lambda_r$ is better expressed as the number of criteria that must agree; the same base level already means three of four criteria in each Freedom sub-index and five of six in Prosperity, and a value between two steps has little effect (Table~\ref{tab:sweep});
\item under the pessimistic rule a higher $\bar\lambda_r$ never improves a class; so a stricter node could look worse because of the parameter, not of the performance;
\item different fractions require a justification from the decision maker; alternatively, they can be inferred from assignment examples \citep{mousseau1998inferring} or treated as uncertain in the SMAA analysis.
\end{enumerate}

\subsection{Limitations and future research}

The results are conditioned by modelling choices: the number of classes and the position of the profiles, the sampling intervals of thresholds and profiles, which are centred on the baseline values, the fixed cutting level in the stochastic analyses, the family of weight distributions considered, and the hierarchical credibility index, whose discordance test becomes more demanding at intermediate nodes and for which coherence across the hierarchy is not guaranteed. The detailed analyses are reported for the pessimistic rule; the sensitivity analysis shows that the robustness conclusions hold under the modified optimistic rule, but the classes themselves can differ substantially between the two rules. The indicators are taken as given, although their construction involves normalisation and aggregation choices by the data producer, and the 2026 update itself changed the hierarchy and revised the historical series. Future research may extend the framework to longitudinal data, exploiting the 1995--2025 series to study the stability of assignments over time; derive conditions under which a credibility-based relation satisfies the coherence properties in a hierarchy, which neither the original nor the normalised credibility index guarantees in this application; include the cutting level among the uncertain parameters; elicit or infer bounds on the weights of the branches; and test whether similar patterns arise with other hierarchical sorting methods and application domains.

\section{Conclusion}
\label{sec:conclusion}

This study examined how country assignments to ordered classes behave when the parameters of a hierarchical ELECTRE TRI-B model vary within plausible intervals, using the 2026 update of the Atlantic Council's Freedom and Prosperity Indexes. By combining MCHP, ELECTRE TRI-B and SMAA-TRI, the analysis moved from a single classification to an interpretation based on possible classes, assignment frequencies and robustness at every node of the hierarchy.

The deterministic classification provides a useful reference but does not describe the stability of the assignments. The hierarchy reveals differences that are hidden at the aggregate level, especially among economic, political and legal freedom and prosperity. When all parameters vary, robustness decreases at every node; almost all of this loss is due to the weights, and its size is governed by the amount of weight uncertainty admitted, whereas variation in thresholds and profiles alone leaves the classification close to the deterministic one. The discordance principle, in turn, is decisive for a small but specific set of countries with markedly uneven profiles, and more often at Freedom and its sub-indices than at the root, an effect that a normalised credibility index removes at the cost of a stronger dependence of the sub-index classes on the weights; when the veto is made stronger, discordance decides many more assignments and the dependence of robustness on the weights almost vanishes. The conclusions on weight uncertainty hold for the three outranking relations of the hierarchical model and for the pessimistic and modified optimistic rules, although the interval between the two rules is wide for countries with polarised profiles.

The article argues that, in hierarchical sorting under uncertainty, category acceptability reported at every node should be part of the result and not a secondary sensitivity check. It shows which assignments are stable, which depend on the weights or on the veto, and where additional preference information would change them. This matters especially in composite-indicator applications, where point classifications may suggest more precision than the model can sustain.

\FloatBarrier
\appendix
\renewcommand{\thesection}{Appendix~\Alph{section}}
\renewcommand{\thetable}{A.\arabic{table}}
\renewcommand{\thefigure}{A.\arabic{figure}}

\section{Additional results of the sensitivity analysis}
\label{app:sensitivity}
\setcounter{table}{0}
\setcounter{figure}{0}
\def\theHtable{A.\arabic{table}}%
\def\theHfigure{A.\arabic{figure}}

Table~\ref{tab:sens_nodes} reports the mean modal-class acceptability at every node for the six configurations of Section~\ref{subsec:res_sensitivity}. Table~\ref{tab:coherence} reports the coherence of the assignments across the hierarchy, and also covers the unmodified optimistic rule.

\begin{table}[!htbp]
\centering
\caption{Mean modal-class acceptability at every node for each outranking relation and assignment rule.}
\label{tab:sens_nodes}
\small
\setlength{\tabcolsep}{4pt}
\begin{adjustbox}{max width=\textwidth}\begin{tabular}{llcccccc}
\toprule
Relation & Rule & Root & Freedom & Economic & Political & Legal & Prosperity \\
\midrule
\multicolumn{8}{l}{\textit{Main SMAA (all parameters vary, $\alpha=1$)}} \\
O1 & pessimistic & 0.71 & 0.70 & 0.70 & 0.79 & 0.75 & 0.74 \\
O1 & mod.\ optimistic & 0.77 & 0.70 & 0.72 & 0.79 & 0.74 & 0.79 \\
O2 & pessimistic & 0.74 & 0.71 & 0.71 & 0.79 & 0.75 & 0.75 \\
O2 & mod.\ optimistic & 0.77 & 0.72 & 0.73 & 0.79 & 0.74 & 0.79 \\
O3 & pessimistic & 0.76 & 0.80 & 0.82 & 0.87 & 0.84 & 0.78 \\
O3 & mod.\ optimistic & 0.79 & 0.77 & 0.85 & 0.85 & 0.83 & 0.82 \\
\addlinespace
\multicolumn{8}{l}{\textit{Fixed weights (thresholds and profiles vary)}} \\
O1 & pessimistic & 0.93 & 0.91 & 0.91 & 0.93 & 0.90 & 0.90 \\
O1 & mod.\ optimistic & 0.95 & 0.91 & 0.92 & 0.95 & 0.89 & 0.92 \\
O2 & pessimistic & 0.92 & 0.90 & 0.91 & 0.92 & 0.90 & 0.90 \\
O2 & mod.\ optimistic & 0.95 & 0.91 & 0.93 & 0.94 & 0.89 & 0.92 \\
O3 & pessimistic & 0.92 & 0.94 & 0.91 & 0.93 & 0.92 & 0.90 \\
O3 & mod.\ optimistic & 0.94 & 0.92 & 0.94 & 0.90 & 0.89 & 0.92 \\
\bottomrule
\end{tabular}
\end{adjustbox}
\end{table}

\begin{table}[!htbp]
\centering
\caption{Coherence across the hierarchy: percentage of the assignments at the root and at Freedom that are below the lowest ($<\min$) or above the highest ($>\max$) class at the direct subcriteria (root: Freedom and Prosperity; Freedom: Economic, Political and Legal), for each relation and assignment rule, including the unmodified optimistic rule.}
\label{tab:coherence}
\small
\setlength{\tabcolsep}{3.5pt}
\begin{adjustbox}{max width=\textwidth}\begin{tabular}{llcccccccc}
\toprule
 & & \multicolumn{4}{c}{Main SMAA} & \multicolumn{4}{c}{Fixed weights} \\
\cmidrule(lr){3-6}\cmidrule(lr){7-10}
 & & \multicolumn{2}{c}{Root} & \multicolumn{2}{c}{Freedom} & \multicolumn{2}{c}{Root} & \multicolumn{2}{c}{Freedom} \\
\cmidrule(lr){3-4}\cmidrule(lr){5-6}\cmidrule(lr){7-8}\cmidrule(lr){9-10}
Relation & Rule & $<\min$ & $>\max$ & $<\min$ & $>\max$ & $<\min$ & $>\max$ & $<\min$ & $>\max$ \\
\midrule
O1 & pessimistic & 0 & 0 & 0 & 0 & 0 & 0 & 0 & 0 \\
 & optimistic & 0.44 & 0 & 0.21 & 0 & 0.30 & 0 & 0.003 & 0 \\
 & mod.\ optimistic & 0 & 0 & 0 & 0 & 0 & 0 & 0 & 0 \\
\addlinespace
O2 & pessimistic & 0 & 0 & 0 & 0 & 0 & 0 & 0 & 0 \\
 & optimistic & 0.50 & 0 & 0.18 & 0 & 0.29 & 0 & 0.003 & 0 \\
 & mod.\ optimistic & 0 & 0 & 0 & 0 & 0 & 0 & 0 & 0 \\
\addlinespace
O3 & pessimistic & 0 & 0.91 & 0.007 & 0.061 & 0 & 0.63 & 0 & 0.095 \\
 & optimistic & 1.25 & 0.004 & 0.11 & 0.010 & 0.50 & 0 & 0.096 & 0 \\
 & mod.\ optimistic & 0 & 0.004 & 0 & 0.010 & 0 & 0 & 0 & 0 \\
\bottomrule
\end{tabular}
\end{adjustbox}
\end{table}

\FloatBarrier

\section*{Acknowledgements}
This work was carried out with the support of the Coordination for the Improvement of Higher Education Personnel, Brazil (CAPES), Finance Code~001; FAPERJ (Grant E-26~200.408/2026); and CNPq (314737/2026-0).

\section*{Declaration of interests}
The authors declare no conflicts of interest.

\section*{Declaration of generative AI and AI-assisted technologies in the manuscript preparation process}
During the preparation of this work the authors used Claude in order to improve the readability and language of the manuscript and to assist with code debugging and refactoring. After using this tool/service, the authors reviewed and edited the content as needed and take full responsibility for the content of the article.

\bibliographystyle{elsarticle-harv}
\bibliography{refs}

\end{document}